\documentclass[letterpaper]{article}
\usepackage[preprint]{aaai2027}
\usepackage[hyphens]{url}
\usepackage{graphicx}
\graphicspath{{./}}  
\usepackage{natbib}
\usepackage{caption}
\usepackage{amsmath}
\usepackage{amssymb}
\usepackage{array}
\usepackage{tabularx}
\usepackage{booktabs}
\usepackage{microtype}
\usepackage{multirow}
\usepackage{amsthm}
\usepackage{tcolorbox}

\copyrighttext{Accepted at AAAI 2027. Includes the technical appendix.\\Code: \url{https://github.com/ZephyrZLi/PhysFD}}

\title{PhysFD: Synthesizing Signals from Physics for Fault Diagnosis Foundation Models}
\author{
    Zeji Li\textsuperscript{\rm 1},
    Minxuan Hu\textsuperscript{\rm 2},
    Linfeng He\textsuperscript{\rm 3},
    Lucas Qingyang Fang\textsuperscript{\rm 4},
    Shen You\textsuperscript{\rm 1},
    Zhongshen Li\textsuperscript{\rm 1},\\
    Luyang Cai\textsuperscript{\rm 1},
    Pengxu Zhu\textsuperscript{\rm 5},
    Liang Xu\textsuperscript{\rm 1},
    Wenxin Zhang\textsuperscript{\rm 6},
    Junkai Ji\textsuperscript{\rm 7},
    Ka-Chun Wong\textsuperscript{\rm 1}\corresponding
}
\affiliations{
    \textsuperscript{\rm 1}City University of Hong Kong\\
    \textsuperscript{\rm 2}Cornell University\\
    \textsuperscript{\rm 3}Beijing Institute for General Artificial Intelligence\\
    \textsuperscript{\rm 4}University of California, Santa Cruz\\
    \textsuperscript{\rm 5}Georgia Institute of Technology\\
    \textsuperscript{\rm 6}University of Chinese Academy of Sciences\\
    \textsuperscript{\rm 7}Shenzhen University\\
    zejili2-c@my.cityu.edu.hk, kc.w@cityu.edu.hk
}

\begin{document}
\maketitle

\begin{abstract}
Driven by the surge of pre-training paradigms, time-series foundation models have achieved promising performance across different tasks and exhibited remarkable adaptability with limited samples.
However, dedicated foundation model development for non-stationary industrial signals remains in a nascent stage, particularly in rotating machinery fault diagnosis, which is vital to averting unplanned downtime and ensuring operational safety. This development is fundamentally constrained by triple bottlenecks: extreme dataset imbalance stemming from isolated collection; incomplete coverage of the physical condition space due to discrete and sparse operating conditions; and low scalability caused by the destructive nature of fault data acquisition.
To address these challenges, we propose PhysFD, a physics-driven foundation model for fault diagnosis. By integrating fault mechanisms with sampling across the physical condition space, we synthesize physically consistent and accurately labeled fault signals along with corresponding physics-driven formulas. This correspondence enables us to construct a large-scale paired dataset to pre-train PhysFD via cross-modal alignment.
Extensive few-shot evaluations across 20 real-world datasets demonstrate that PhysFD outperforms the strongest baseline by an average of 17.2\% in accuracy and 19.0\% in F1 score. Additionally, pre-training on our physics-driven synthesized data yields a 6.8\% improvement over real-world data under equivalent scales.
\end{abstract}

\section{Introduction}
Rotating machinery underpins critical infrastructure in sectors such as manufacturing, energy and transportation~\citep{li2026compressorshm}. During prolonged operation under complex conditions, component degradation such as bearing and gear localized defects inevitably triggers system failures, leading to substantial economic losses and safety hazards~\citep{chen2025imperfectdata,li2026compressorshm}. Therefore, reliable intelligent fault diagnosis (FD) is paramount to ensuring the secure and efficient functioning of industrial systems~\citep{tama2022deeplearningvibration}.

\begin{figure}[t]
    \centering
    \includegraphics[width=\columnwidth]{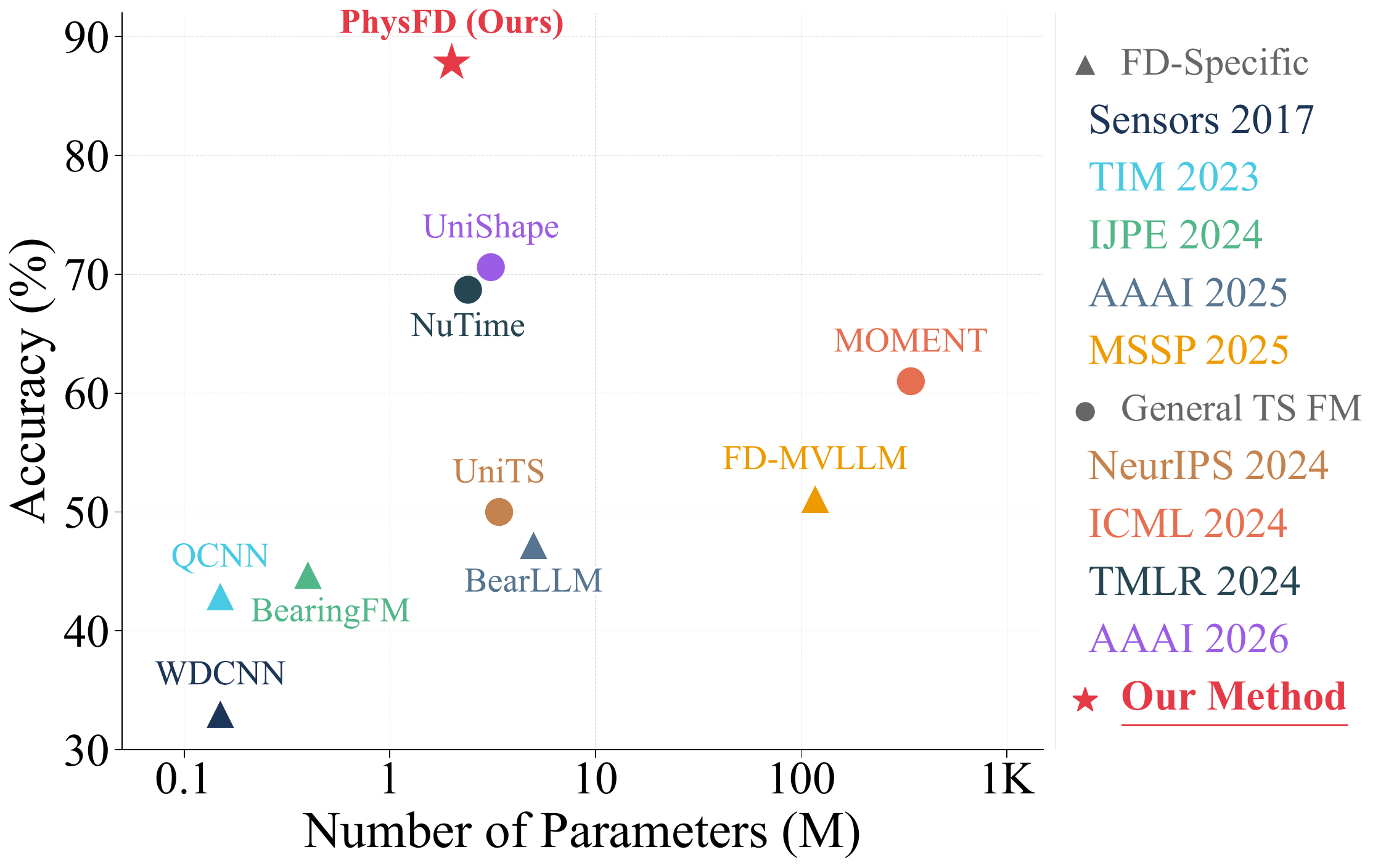}
    \caption{Model performance comparison in terms of both accuracy and parameter size. Our method, denoted by the red star, outperforms FD-specific and general TS baselines in accuracy while maintaining a compact parameter size.}
    \label{fig:comparison}
\end{figure}

To enable efficient autonomous operation and reduce reliance on expert knowledge, automatic feature learning has become the mainstream approach in data-driven fault diagnosis~\citep{qiu2023deeplearningreview}. Various approaches represented by convolutional neural networks~\citep{jia2022multiscalecnn} and Transformers~\citep{fang2022clformer} achieve virtually saturated diagnostic accuracy when supplied with abundant and fully labeled training data.
In practical industrial scenarios, however, rotating machinery operates in normal states throughout most of its lifecycle~\citep{chen2024ganimbalancedreview,deng2025ganpinn}. This operational pattern leads to extremely scarce fault data, which hinders conventional data-driven methods from balancing model generalization with diagnostic precision~\citep{nie2026faultdiagnosisreview,liang2023fewshotreview}.

Advances in self-supervised learning have driven foundation models in NLP, CV, and Time Series (TS) to emerge as a powerful paradigm for few-shot adaptation~\citep{brown2020gpt3,radford2021clip,goswami2024moment}.
Inspired by this success, a compelling question naturally arises: how can we develop a pre-trained foundation model tailored to rotating machinery fault signals? While conceptually intuitive, realizing this vision is riddled with fundamental constraints: \textbf{(1) Imbalanced Size:} Datasets are collected independently and differ by orders of magnitude in size. This imbalance biases the resulting model and introduces systematic performance deviations.
\textbf{(2) Sparse Coverage:} Each dataset covers only a small, discrete subset of operating conditions and damage severities, restricting the model to capturing only a fraction of actual fault behaviors.
\textbf{(3) Bounded Scaling:} Fault data entails high acquisition costs. It requires a destructive process that drives equipment to failure, and thus fails to scale with escalating training requirements (see Appendix~E for details).

To address the aforementioned challenges, we propose PhysFD, a physics-driven foundation model for fault diagnosis. Grounded in the analytical modeling of fault mechanisms, we define faults through explicit structural forms and sample diverse fault states across four physical dimensions: kinematics, structural characteristics, damage severity, and measurement configurations. This yields a vast volume of physically consistent and accurately labeled signals, effectively alleviating the three preceding constraints. Specifically,
\textbf{(1) Unified-Scale Synthesis:} The synthesis volume is decoupled from real-world collection limits, eliminating size discrepancies between datasets.
\textbf{(2) Dense Manifold Exploration:} By densely mapping the physical manifold, this approach covers diverse operating conditions and damage severities, bridging the gaps between discrete states.
\textbf{(3) Non-Destructive Generation:} Obviating the reliance on prohibitive destructive experiments thereby enables flexible data expansion to satisfy training requirements.
Building upon this, we establish a large-scale paired dataset derived from the mapping between fault signals and physical formulas to pre-train PhysFD through cross-modal alignment. As illustrated in Fig.~\ref{fig:comparison}, extensive few-shot evaluations across 20 real-world datasets demonstrate that PhysFD outperforms both task-specific fault diagnosis models and general time-series foundation models, achieving an optimal balance between efficiency and performance.

Our contributions are summarized as follows:
\begin{itemize}
    \item We introduce PhysFD, a physics-driven foundation model for fault diagnosis. Derived from underlying fault mechanisms, we analytically sample physical state spaces to synthesize a diverse multitude of annotated fault signals, each paired with its corresponding physical formula to construct a large-scale signal-formula paired dataset.
    \item To the best of our knowledge, this is the first work to integrate synthesized physical signals and formulas through cross-modality alignment for pre-training fault diagnosis foundation models.
    \item Experimental results show that PhysFD achieves an average gain of 17.2\% in accuracy and 19.0\% in F1 score over the strongest baselines, while pre-training on our physics-driven synthesized data outperforms pre-training on real-world data at an equivalent scale by 6.8\%.
\end{itemize}

\section{Related Work}

\subsection{Foundation Models for Fault Diagnosis}
As foundation models demonstrate success across general domains, their application to industrial vibration-based fault diagnosis has attracted growing research interest.
For instance, RmGPT~\citep{wang2024rmgpt} employs autoregressive pre-training and utilizes a prompt token mechanism for multi-task fault diagnosis.
BearingFM~\citep{lai2024bearingfm} introduces envelope spectrum augmentation based on fault mechanisms for contrastive pre-training on unlabeled vibration signals.
UniTS-FD~\citep{zhang2025unitsfd} integrates multi-scale feature fusion into the UniTS backbone for domain pre-training and adopts P-LoRA for efficient downstream adaptation.
UniFault~\citep{eldele2025unifault} aligns datasets with varying sampling rates and channel configurations via channel unification and cross-domain temporal fusion for joint pre-training.
However, limited by dataset diversity, pre-training and evaluation in these methods remain confined to the same data sources.

\subsection{Time Series Synthesis}
Serving as a scalable alternative to real-world data collection, synthetic data generation has gained increasing attention in pre-training time series foundation models.
ForecastPFN~\citep{dooley2023forecastpfn} constructs signals by composing trend and seasonal components through linear-exponential growth with sinusoidal harmonics. KernelSynth~\citep{ansari2024chronos} and TimePFN~\citep{taga2025timepfn} instead compose randomly sampled Gaussian process kernels to synthesize pre-training signals.
CauKer~\citep{xie2025cauker} further combines kernel synthesis with structural causal models to generate causally coherent synthetic time series.
SymTime~\citep{wang2025symtime} derives synthetic data by constructing symbolic expressions from randomly assembled mathematical operators and propagating sampled inputs through these expressions.
Despite these advances, these methods lack physical mechanism constraints. The resulting signals do not directly correspond to physical fault conditions, failing to provide meaningful diagnostic representations.
Therefore, physically grounded synthetic pre-training for generalizable fault diagnosis remains largely unexplored.

\begin{figure*}[t]
    \centering
    \includegraphics[width=0.95\textwidth]{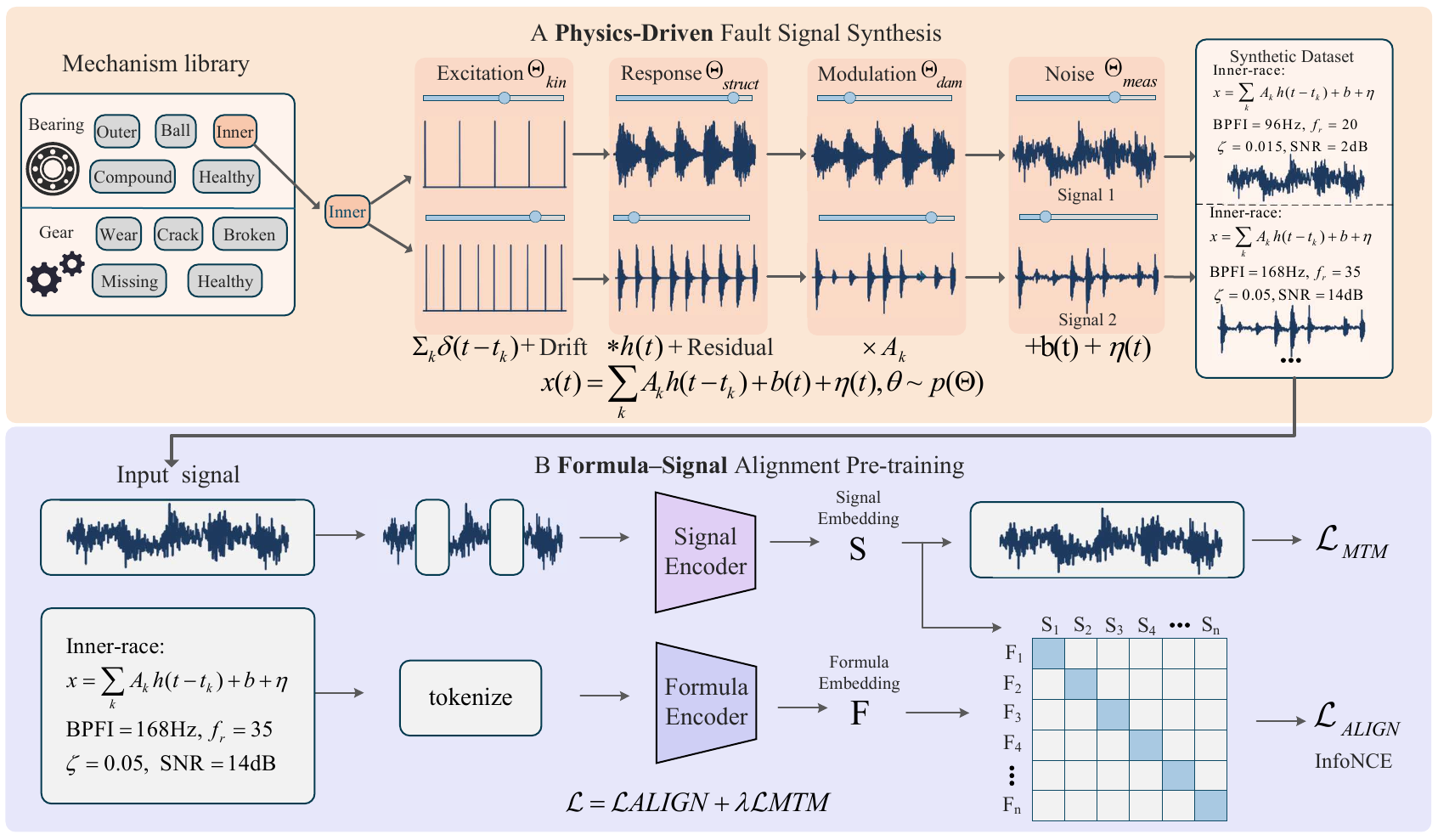}
    \caption{Overview of PhysFD. (A) Physics-driven fault signal synthesis pipeline, where diverse signals are generated alongside their corresponding physical formulas across four physical dimensions. (B) Signal--formula alignment pre-training framework, which jointly optimizes the signal and formula encoders using contrastive alignment and masked time-series modeling losses.}
    \label{fig:method}
\end{figure*}

\section{Methodology}
This section introduces PhysFD, a physics-driven foundation model for rotating machinery fault diagnosis.
As illustrated in Figure~\ref{fig:method}, PhysFD consists of two stages.
In Stage 1, we formalize bearing and gear fault mechanisms into analytical formulas, sample the resulting physical condition space and incorporate stochastic perturbations to yield a paired dataset.
In Stage 2, the paired signals and tokenized formulas are mapped into a shared embedding space via a signal encoder and a formula encoder, trained jointly through cross-modal contrastive alignment and masked time-series modeling.

\subsection{Bearing Signal Modeling}\label{sec:bearing}

Bearing faults typically manifest as a sequence of periodic impulses. These distinctive impulse patterns are triggered whenever the rotating structure repeatedly encounters a localized surface defect during operation~\citep{mcfadden1984vibration}.
Based on this physical process, we formalize the fault vibration signal as:
\begin{equation}
    x(t) = \sum_k A_k \, h(t - t_k) + b(t) + \eta(t),
    \label{eq:bearing}
\end{equation}
where $A_k$ and $t_k$ denote the amplitude and occurrence time of the $k$-th impulse, respectively, and $h(t)$ represents the structural impulse response of the transmission path, convolving with the excitation train $\sum_k \delta(t - t_k)$ to yield the physical response $h(t - t_k)$. Additionally, $b(t)$ and $\eta(t)$ account for the operational background vibration and additive measurement noise.
The three primary fault categories, comprising outer race, inner race, and ball defects, differ mainly in the temporal spacing $t_k$ and amplitude modulation $A_k$ of these impulses.

Specifically, the defects on different bearing components correspond to distinct fault characteristic frequencies $f_\text{fault}$, which directly determine the impulse occurrence time $t_k$ with a small random temporal jitter $\varepsilon_k$:
\begin{equation}
    t_k = \frac{k}{f_\text{fault}} + \varepsilon_k,
    \label{eq:tk}
\end{equation}
The fault characteristic frequency $f_\text{fault}$ corresponds to the outer race fault frequency ($f_\text{BPFO}$), inner race fault frequency ($f_\text{BPFI}$), or ball fault frequency ($f_\text{BSF}$).
According to bearing kinematics~\citep{randall2011rolling}, these frequencies are analytically calculated through Eqs.~\eqref{eq:bpfo}--\eqref{eq:bsf}:
\begin{equation}
    f_\text{BPFO} = \frac{n}{2} f_r \left(1 - \frac{d}{D}\cos\alpha\right),
    \label{eq:bpfo}
\end{equation}
\begin{equation}
    f_\text{BPFI} = \frac{n}{2} f_r \left(1 + \frac{d}{D}\cos\alpha\right),
    \label{eq:bpfi}
\end{equation}
\begin{equation}
    f_\text{BSF} = \frac{D}{2d} f_r \left[1 - \left(\frac{d}{D}\cos\alpha\right)^{2}\right],
    \label{eq:bsf}
\end{equation}
where $f_r$ denotes the shaft rotation frequency and $n$ is the number of rolling elements; the geometric traits are defined by the rolling element diameter $d$, the pitch circle diameter $D$, and the contact angle $\alpha$.

Apart from the temporal spacing $t_k$, the fault categories are further distinguished by the amplitude sequence $A_k$. While outer race defects remain stationary relative to the sensor, inner race and ball defects undergo periodic spatial rotation. This motion introduces rotational modulation into their respective impulse amplitudes, with baseline amplitude $A$ and modulation index $\beta$, modeled as~\citep{randall2011rolling}:
\begin{equation}
    \text{Outer race:} \quad A_k = A,
    \label{eq:amp_outer}
\end{equation}
\begin{equation}
    \text{Inner race:} \quad A_k = A\bigl[1 + \beta\cos(2\pi f_r t_k)\bigr],
    \label{eq:amp_inner}
\end{equation}
\begin{equation}
    \text{Ball:} \quad A_k = A\bigl[1 + \beta\cos\bigl(\pi f_r(1-\tfrac{d}{D}\cos\alpha)\, t_k\bigr)\bigr].
    \label{eq:amp_ball}
\end{equation}
In the healthy condition, $x(t)$ naturally reduces to $b(t) + \eta(t)$. Appendix~A supplements the bearing signal modeling.

\subsection{Gear Signal Modeling}\label{sec:gear}

Distinct from discrete bearing impulses, gear vibrations present continuous periodic harmonics at the gear mesh frequency (GMF).
These periodic waveforms are modulated in both amplitude and phase under faulty conditions, with localized defects contributing additional synchronous impulses~\citep{mcfadden1986gear}.
Accordingly, we define the composite gear fault signal as:
\begin{equation}
    x(t) = \sum_{k=1}^{K_g} A_k(t)\cos(2\pi k f_\text{GMF} t + \varphi_k(t)) + p(t) + \eta(t),
    \label{eq:gear}
\end{equation}
\begin{equation}
    p(t) = \sum_k A_p\, h_g(t-t_k),
    \label{eq:gear_p}
\end{equation}
where $A_k(t)$ and $\varphi_k(t)$ represent the time-varying amplitude and phase modulations for the $k$-th harmonic, respectively, and $p(t)$ models the localized fault impulses combining the gear impulse amplitude $A_p$ and structural response $h_g(t)$. The meshing frequency $f_\text{GMF}$ is determined by the rotational frequency $f_r$ and tooth count $Z$.

Different harmonic amplitude and phase modulations ($A_k(t)$, $\varphi_k(t)$), and impulse amplitudes ($A_p$) yield distinct fault patterns:
\textbf{wear} is driven by amplitude modulation;
\textbf{crack} is characterized by phase modulation alongside intermittent impulses;
\textbf{missing tooth} couples intense amplitude modulation with persistent impulses;
and \textbf{broken tooth} simultaneously maximizes amplitude modulation, phase modulation, and impulses.
Under the healthy condition, the signal reduces to the unmodulated baseline ($A_k = 1, \varphi_k = 0, p = 0$), comprising only meshing harmonics and additive noise $\eta(t)$. Gear signal modeling is complemented by Appendix~A.

\subsection{Physical Condition Space}\label{sec:condition_space}

The same fault mechanism manifests as highly diverse signals across real-world datasets, stemming not from variations in the underlying physics, but rather from shifts in independent operating conditions~\citep{zhao2024domaingeneralization}.
To simulate this diversity, we generalize the formulated physical mechanisms by incorporating these independent degrees of freedom into a Cartesian product space:
\begin{equation}
    \Theta = \Theta_\text{kin} \times \Theta_\text{struct} \times \Theta_\text{dam} \times \Theta_\text{meas},
    \label{eq:theta}
\end{equation}
Here, a comprehensive physical state $\theta \sim p(\Theta)$ is sampled independently along each axis to generate every individual signal.
Specifically, these four constituent axes construct the physical space:
$\Theta_\text{kin}$ dictates kinematics to determine fault characteristic frequencies under varying rotational speeds;
$\Theta_\text{struct}$ reflects structural characteristics to simulate signal propagation across differing mechanical configurations;
$\Theta_\text{dam}$ quantifies different severities of the defect;
and $\Theta_\text{meas}$ encompasses the measurement configurations of the data acquisition process.
Specific parameter ranges and sampling distributions for each axis are tabulated in Appendix~B. Based on the models in Eqs.~\eqref{eq:bearing} and~\eqref{eq:gear} and their extended formulations in Appendix~A, we substitute the sampled parameters into these formulations to synthesize physically consistent fault signals along with their corresponding formulas.

\subsection{Stochastic Perturbation}\label{sec:stochastic}

In real-world scenarios, signals collected from the same machine under identical configurations exhibit discrepancies across different operating periods due to inherent hardware and execution uncertainties~\citep{antoni2009cyclostationarity}.
We account for these stochastic fluctuations through three specific components incorporated into the generation process. The \textbf{Residual} component introduces random variations directly into individual impulse responses. The \textbf{Cyclic} component models inter-tooth manufacturing variations, where each tooth imparts a unique gain that repeats every full rotation. The \textbf{Drift} component provides a slowly-varying perturbation that develops gradually over the entire sequence.
Notably, the Cyclic component is generated exclusively for gear signals to simulate gear-specific periodic behaviors.
This joint formulation allows the framework to synthesize diverse signals even under identical operating conditions.
Perturbation equations and parameter settings are presented in Appendix~C.

\subsection{Signal-Formula Alignment Pre-training}

Leveraging these signal-formula pairs, we employ a contrastive pretraining paradigm inspired by CLIP~\citep{radford2021clip}. Each synthesized signal is first normalized at the instance level to eliminate amplitude variations across samples, and then partitioned into fixed-length segments. These segments are further divided into non-overlapping patches for embedding via a Transformer-based signal encoder.
To enhance the capability of the signal encoder to capture temporal dependencies, a fixed ratio of patches is randomly masked and reconstructed through a linear projection, yielding the masked time-series modeling objective:
\begin{equation}
    L_{MTM} = \frac{1}{|M|}\sum_{j \in M} \|p_j - \hat{p}_j\|^2,
    \label{eq:mtm}
\end{equation}
where $M$ is the set of masked patches, $p_j$ denotes the original patch value, and $\hat{p}_j$ is its reconstructed counterpart.

The corresponding formula string is tokenized and encoded by a Transformer-based formula encoder. To align the two modalities, we adopt a bidirectional contrastive learning objective. Let $S_i$ and $F_i$ denote the projected embeddings of the $i$-th signal and its paired formula within a batch of size $N$, respectively. Following~\citep{he2020momentum}, we stabilize this contrastive objective by maintaining momentum-updated versions of both encoders to populate a large cross-batch feature queue. This mechanism directly reduces the reliance on large batch sizes.
The similarity is computed via cosine similarity, denoted as $\text{sim}$ and scaled by a learnable temperature $\tau$. The conditional probability of matching the signal to its corresponding formula is defined as:
\begin{equation}
    p_i^{sf} = \frac{\exp(\mathrm{sim}(S_i, F_i)/\tau)}{\sum_{j=1}^N \exp(\mathrm{sim}(S_i, F_j)/\tau)},
\end{equation}
Meanwhile, the formula-to-signal probability $p_i^{fs}$ is defined symmetrically by exchanging $S_i$ and $F_i$. The alignment loss is formulated as:
\begin{equation}
    L_{ALIGN} = -\frac{1}{2N}\sum_{i=1}^N \left[\log p_i^{sf} + \log p_i^{fs}\right],
    \label{eq:align}
\end{equation}

The overall pre-training objective combines both terms:
\begin{equation}
    L = L_{ALIGN} + \lambda L_{MTM},
    \label{eq:total_loss}
\end{equation}
where $L_{ALIGN}$ serves as the primary alignment objective, and $L_{MTM}$ acts as an auxiliary self-supervised task to enhance temporal feature learning.
The pre-trained signal encoder is subsequently utilized as the backbone for downstream fault diagnosis fine-tuning.

\begin{table*}[t]
\centering
{\small
\setlength{\tabcolsep}{0.5mm}
\newcolumntype{Y}{>{\centering\arraybackslash}X}
\begin{tabularx}{\textwidth}{l|YY|YY|YY|YY|YY|YY|YY|YY|YY|YY}
\toprule
\multirow{2}{*}{\textbf{Dataset}} & \multicolumn{2}{|c|}{WDCNN} & \multicolumn{2}{c|}{QCNN} & \multicolumn{2}{c|}{BearingFM} & \multicolumn{2}{c|}{BearLLM} & \multicolumn{2}{c|}{UniTS} & \multicolumn{2}{c|}{FDMVLLM} & \multicolumn{2}{c|}{MOMENT} & \multicolumn{2}{c|}{NuTime} & \multicolumn{2}{c|}{UniShape} & \multicolumn{2}{c|}{\textbf{Ours}} \\
\cmidrule(lr){2-3} \cmidrule(lr){4-5} \cmidrule(lr){6-7} \cmidrule(lr){8-9} \cmidrule(lr){10-11} \cmidrule(lr){12-13} \cmidrule(lr){14-15} \cmidrule(lr){16-17} \cmidrule(lr){18-19} \cmidrule(lr){20-21}
 & F1 & Acc & F1 & Acc & F1 & Acc & F1 & Acc & F1 & Acc & F1 & Acc & F1 & Acc & F1 & Acc & F1 & Acc & F1 & Acc \\
\midrule
BJTU & 20.9 & 22.3 & 35.8 & 40.9 & 38.6 & 42.4 & 37.9 & 41.5 & 34.4 & 41.1 & 36.0 & 44.3 & 40.6 & 42.3 & \underline{56.8} & 57.2 & 54.8 & \underline{60.0} & \textbf{86.0} & \textbf{86.1} \\
Centri & 16.0 & 16.5 & 25.6 & 28.6 & 32.5 & 35.0 & 33.4 & 36.1 & 27.7 & 29.4 & 28.8 & 33.7 & 52.8 & 57.2 & 56.2 & 58.0 & \underline{57.0} & \underline{62.6} & \textbf{89.6} & \textbf{89.9} \\
CWRU & 31.1 & 33.7 & 44.6 & 49.7 & 46.2 & 52.4 & 75.8 & 77.2 & 84.7 & 85.0 & 87.3 & 88.0 & 86.4 & 86.7 & 91.8 & 92.0 & \underline{92.0} & \underline{92.3} & \textbf{98.6} & \textbf{98.6} \\
DIRG & 35.0 & 35.7 & 43.7 & 45.4 & 43.0 & 46.0 & 36.9 & 43.1 & 49.5 & 51.0 & 51.5 & 55.3 & 45.9 & 50.8 & \underline{73.1} & \underline{73.8} & 68.1 & 69.9 & \textbf{85.4} & \textbf{87.3} \\
HIT & 39.0 & 39.4 & 49.4 & 56.2 & 44.6 & 50.3 & 61.3 & 64.6 & 41.0 & 45.4 & 44.5 & 48.9 & \underline{81.0} & \underline{81.9} & 75.2 & 76.0 & 77.7 & 79.8 & \textbf{100.0} & \textbf{100.0} \\
HUST & 31.8 & 34.2 & 36.3 & 37.4 & 37.1 & 42.1 & 50.5 & 51.7 & 39.2 & 45.4 & 46.1 & 50.9 & 61.0 & 62.2 & \underline{64.5} & \underline{66.2} & 59.1 & 61.0 & \textbf{90.1} & \textbf{90.4} \\
HUSTM & 21.2 & 23.3 & 24.7 & 27.5 & 20.5 & 25.4 & 34.6 & 36.6 & 25.4 & 28.1 & 19.8 & 26.9 & 44.4 & 47.8 & 49.2 & 52.0 & \underline{59.3} & \underline{62.5} & \textbf{82.6} & \textbf{82.9} \\
IMS & 44.5 & 48.8 & 34.3 & 38.8 & 57.7 & 60.7 & 51.0 & 53.4 & 54.9 & 61.8 & 52.7 & 60.1 & 64.8 & 66.0 & \underline{87.1} & \underline{87.1} & 79.1 & 80.8 & \textbf{99.7} & \textbf{99.7} \\
JNU & 25.6 & 26.2 & 50.4 & 58.1 & 47.7 & 56.1 & 36.3 & 38.6 & 40.7 & 47.8 & 35.9 & 41.8 & 48.5 & 52.3 & 63.8 & 66.9 & \underline{66.5} & \underline{69.5} & \textbf{89.4} & \textbf{89.5} \\
KAIST & 32.0 & 34.5 & 46.2 & 50.3 & 35.5 & 43.2 & 37.3 & 38.6 & 46.6 & 53.9 & 41.6 & 47.4 & 40.6 & 44.8 & \underline{62.2} & \underline{66.1} & 60.5 & 64.7 & \textbf{75.9} & \textbf{76.9} \\
MFPT & 33.2 & 36.1 & 49.8 & 53.8 & 41.5 & 45.7 & 56.5 & 59.8 & 53.4 & 58.5 & 62.3 & 65.3 & 82.3 & 82.7 & \underline{88.8} & \underline{89.8} & 83.3 & 83.7 & \textbf{96.3} & \textbf{96.4} \\
NREL & 51.9 & 55.5 & 57.2 & 60.1 & 55.2 & 57.1 & 67.4 & 69.8 & 67.2 & 70.3 & 65.3 & 67.6 & 79.5 & 80.3 & \underline{92.0} & \underline{92.2} & 89.1 & 89.9 & \textbf{100.0} & \textbf{100.0} \\
Ottawa & 43.3 & 46.8 & 38.3 & 45.2 & 42.7 & 51.2 & 34.9 & 38.2 & 67.0 & 70.9 & 60.5 & 66.8 & \textbf{71.8} & \textbf{74.8} & 58.1 & 58.4 & 60.2 & 62.9 & \underline{70.0} & \underline{71.2} \\
PHM09 & 28.2 & 35.7 & 27.5 & 33.6 & 36.2 & 41.1 & 40.7 & 43.5 & 36.6 & 41.3 & 37.7 & 43.4 & 59.3 & 61.3 & 52.7 & 53.1 & \underline{65.2} & \underline{66.2} & \textbf{72.8} & \textbf{73.0} \\
PU & 37.6 & 38.9 & 47.0 & 53.1 & 38.6 & 44.6 & 47.1 & 48.8 & 44.9 & 47.8 & 48.2 & 51.2 & 52.5 & 53.5 & \underline{60.7} & 61.1 & 60.0 & \underline{62.8} & \textbf{73.1} & \textbf{74.0} \\
SDUST & 27.7 & 28.9 & 34.9 & 41.8 & 35.0 & 40.0 & 37.6 & 41.2 & 46.5 & 51.0 & 41.6 & 47.2 & 49.2 & 50.7 & 58.5 & 59.0 & \underline{62.5} & \underline{64.5} & \textbf{82.9} & \textbf{83.0} \\
SEUST & 24.4 & 27.0 & 26.2 & 30.8 & 34.1 & 39.0 & 31.3 & 36.4 & 28.0 & 35.1 & 35.9 & 42.6 & 41.0 & 48.2 & 56.4 & 56.7 & \underline{65.2} & \underline{65.6} & \textbf{86.2} & \textbf{86.8} \\
THUG & 23.7 & 26.4 & 25.1 & 28.3 & 27.8 & 31.4 & 26.3 & 29.6 & 35.7 & 38.2 & 34.9 & 37.3 & 42.2 & 45.6 & 51.3 & 55.7 & \underline{58.4} & \underline{61.1} & \textbf{82.5} & \textbf{83.3} \\
UOC & 13.9 & 14.5 & 17.7 & 19.3 & 22.6 & 23.5 & 22.8 & 24.1 & 12.7 & 19.4 & 14.9 & 22.1 & 25.3 & 33.6 & \underline{51.0} & 51.7 & 50.5 & \underline{52.4} & \textbf{87.5} & \textbf{87.7} \\
XJTU & 35.8 & 36.5 & 51.0 & 59.9 & 65.0 & 67.2 & 68.0 & 70.3 & 75.2 & 79.4 & 76.3 & 80.6 & 97.5 & 97.5 & \textbf{100.0} & \textbf{100.0} & \underline{99.6} & \underline{99.6} & \textbf{100.0} & \textbf{100.0} \\
\midrule
\textbf{Average} & 30.8 & 33.0 & 38.3 & 42.9 & 40.1 & 44.7 & 44.4 & 47.2 & 45.6 & 50.0 & 46.1 & 51.1 & 58.3 & 61.0 & 67.5 & 68.7 & 68.4 & 70.6 & \textbf{87.4} & \textbf{87.8} \\
\bottomrule
\end{tabularx}
}

\caption{Few-shot fault diagnosis results in F1 score and accuracy averaged over $K \in \{1,3,5\}$ shots across 20 real-world benchmarks and compared methods. The best results for each dataset are highlighted in \textbf{bold}, and the second-best results are \underline{underlined}. Our results are averaged over 5 seeds.}
\label{tab:main_results}
\end{table*}

\section{Experiments}

We evaluate the effectiveness of PhysFD from multiple perspectives, focusing on the following core research questions:
\begin{itemize}
    \item \textbf{RQ1:} Can PhysFD pretrained on synthetic signals outperform state-of-the-art FD-specific and time-series foundation models in few-shot fault diagnosis?
    \item \textbf{RQ2:} How does PhysFD synthetic data perform as a pre-training source compared to statistical synthesis methods and real-world data?
    \item \textbf{RQ3:} What impacts do the synthetic data generation scheme and the pre-training strategy have on the performance of PhysFD?
    \item \textbf{RQ4:} What are the effects of model size and synthetic data volume on the performance trends of PhysFD?
    \item \textbf{RQ5:} Can PhysFD synthetic data closely match the physical characteristics of real-world fault diagnosis signals?
\end{itemize}
\subsection{Experimental Setup}
We pre-train PhysFD on synthetic signals of 10B data points with a 1024 sample length and a 32 patch length, applying a 30\% masking ratio for the MTM objective. To validate its few-shot transferability, the pre-trained model is then assessed on 20 real-world datasets, which cover bearing data: CWRU~\citep{smith2015rolling}, DIRG~\citep{daga2019politecnico}, HIT~\citep{hou2023inter}, IMS~\citep{lee2007ims}, JNU~\citep{li_sequential_2013}, KAIST~\citep{jung2023vibration}, MFPT~\citep{bechhoefer2013mfpt}, Ottawa~\citep{huang2018bearing}, PU~\citep{lessmeier2016condition}, and XJTU-SY~\citep{wang2018hybrid}; gear data: BJTU~\citep{liu2024review}, NREL~\citep{sheng2012grc}, PHM2009~\citep{phmsociety2009}, THUG~\citep{chen2024mcc5thu}, and UOC~\citep{cao2018preprocessing}; bearing-gear hybrid datasets: HUST~\citep{zhao2024domaingeneralization}, SEUST~\citep{shao2018highly}, and SDUST~\citep{wang2024attention}; pump data: Centrifugal; and motor data: HUST-Motor~\citep{zhao2025multimodal}. During the evaluation phase, we randomly select $K \in \{1, 3, 5\}$ shots per class for downstream adaptation, while the remaining samples are reserved for testing. Accuracy and F1 score serve as the evaluation metrics to quantify the performance. More implementation configurations and detailed dataset descriptions are provided in Appendix~D and E.

\subsection{Baselines}
We compare our proposed method against two categories of baselines. The FD-specific models include WDCNN~\citep{zhang2017wdcnn}, QCNN~\citep{liao2023qttention}, BearingFM~\citep{lai2024bearingfm}, BearLLM~\citep{peng2025bearllm}, and FD-MVLLM~\citep{li2025fdmvllm}. Meanwhile, the general time-series foundation models comprise MOMENT~\citep{goswami2024moment}, UniTS~\citep{gao2024units}, NuTime~\citep{lin2024nutime}, and UniShape~\citep{liu2026unishape}, which are pre-trained on large-scale general time-series corpora.

\subsection{Main Results (RQ1)}
Table~\ref{tab:main_results} presents the few-shot fault diagnosis results. PhysFD ranks first in 19 out of 20 evaluation scenarios, with 100\% diagnostic accuracy on three datasets, and yields improvements of 19.0\% in F1 score and 17.2\% in accuracy over the strongest baseline. Notably, our proposed method also exhibits robust few-shot transferability to novel equipment and fault types, such as motors and pumps that are not covered in the pre-training data. Furthermore, we observe that the extensive pre-training on large-scale temporal sequences empowers most time-series foundation models to outperform FD-specific models in few-shot settings. PhysFD, however, capitalizes on both paradigms by integrating synthesized signals with physical fault mechanisms, thereby achieving superior performance. Complete results are reported in Appendix~F.

\begin{table}[t]
\centering
\small
\newcolumntype{Z}{>{\centering\arraybackslash}X}
\begin{tabularx}{\columnwidth}{lZZZ}
\toprule
\textbf{Data Source} & \textbf{F1} & \textbf{Acc} & \textbf{$\Delta$Acc} \\
\midrule
PhysFD (Ours)   & \textbf{79.2}$\pm$1.4 & \textbf{80.1}$\pm$1.1 & --     \\
Real Data       & 71.6$\pm$1.7 & 73.3$\pm$1.5 & $-6.8$  \\
CauKer          & 59.6$\pm$1.6 & 61.1$\pm$1.7 & $-19.0$ \\
SymTime         & 56.1$\pm$1.9 & 58.5$\pm$1.6 & $-21.6$ \\
\bottomrule
\end{tabularx}

\caption{Averaged performance comparison across different pre-training data sources, based on the identical PhysFD model architecture. $\Delta\text{Acc}$ denotes the accuracy degradation relative to PhysFD.}
\label{tab:synth_comparison}
\end{table}

\begin{figure}[t]
    \centering
    \includegraphics[width=\columnwidth]{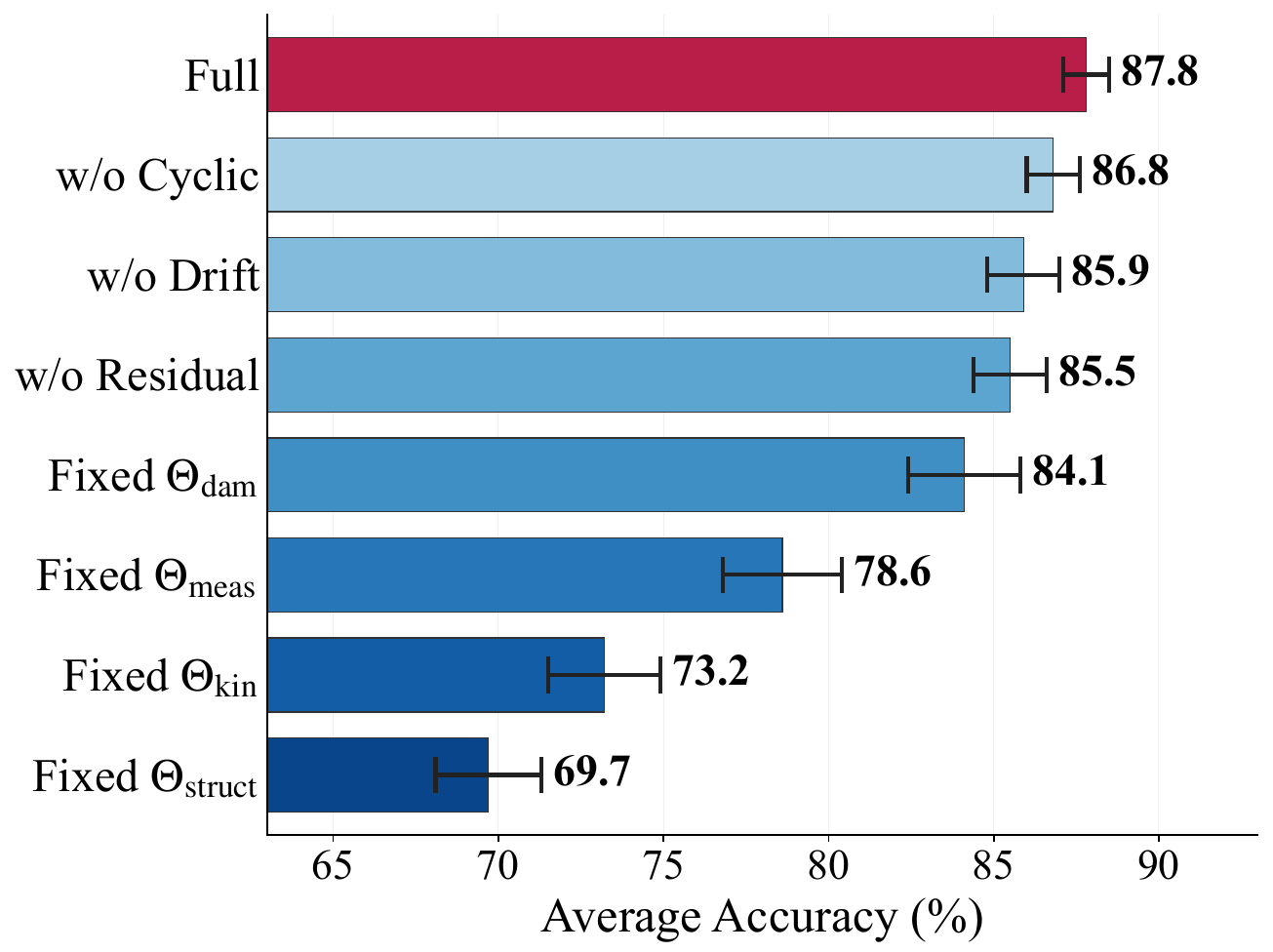}
    \caption{Ablation study over the physical condition axes and stochastic perturbation components.}
    \label{fig:synth_ablation}
\end{figure}

\subsection{Pre-training Data Source Comparison (RQ2)}
We evaluate PhysFD synthetic data against two types of baseline sources with an equivalent scale of 2B time points: statistical synthesis methods including CauKer~\citep{xie2025cauker} and SymTime~\citep{wang2025symtime}, along with real-world FD data. To ensure a fair comparison, we remove the formula-signal alignment branch, retaining only the MTM pre-training objective. Specifications of the real-data pre-training source are elaborated in Appendix~F.

As shown in Table~\ref{tab:synth_comparison}, CauKer and SymTime exhibit limited performance due to the lack of underlying physical mechanisms. In contrast, PhysFD achieves superior performance, exceeding the statistical baselines and even the real-world FD data with a 6.8\% accuracy gain.
We attribute this to the insufficient diversity caused by discrete devices and operating conditions in real-world datasets. The physics-driven synthesis mechanism enables dense sampling within a continuous condition space, thereby broadening data coverage.

\begin{table}[t]
\centering
\small
\newcolumntype{Z}{>{\centering\arraybackslash}X}
\begin{tabularx}{\columnwidth}{lZZZ}
\toprule
\textbf{Variant} & \textbf{F1} & \textbf{Acc} & \textbf{$\Delta$Acc} \\
\midrule
Full                  & \textbf{87.4}$\pm$0.6 & \textbf{87.8}$\pm$0.7 & --     \\
w/o MTM               & 85.4$\pm$1.1 & 85.7$\pm$0.9 & $-2.1$ \\
w/o Formula           & 84.2$\pm$0.9 & 84.6$\pm$1.2 & $-3.2$ \\
w/o InfoNCE           & 81.3$\pm$1.1 & 81.8$\pm$1.6 & $-6.0$ \\
Scratch               & 32.5$\pm$2.5 & 37.8$\pm$1.9 & $-50.0$ \\
\bottomrule
\end{tabularx}

\caption{Ablation study on different pre-training strategies, where $\Delta\text{Acc}$ denotes the accuracy degradation relative to Full.}
\label{tab:ablation}
\end{table}

\subsection{Ablation Study (RQ3)}
To disentangle the respective contributions of PhysFD, we execute ablation studies across two orthogonal dimensions to examine the impacts of synthetic data designs and pre-training strategies on model performance.

\textbf{Data Construction Ablation.} We compare seven experimental variants spanning the four physical condition axes and three random perturbation components. The former restrict sampling diversity by fixing a single axis to a constant configuration, while the latter remove the respective components.

As illustrated in Figure~\ref{fig:synth_ablation}, ablating any individual component consistently leads to performance degradation. Fixing the structural axis $\Theta_\text{struct}$ causes the most pronounced performance drop, as it simulates feature variations across different machines. The kinematics axis $\Theta_\text{kin}$ and the measurement axis $\Theta_\text{meas}$ constitute additional primary sources of degradation, reflecting operational variations and noise conditions respectively. Furthermore, introducing a moderate degree of physical perturbation into the generation process also enhances overall performance.

\textbf{Pre-training Strategy Ablation.} We analyze the impacts of different pre-training strategies through four variants: w/o InfoNCE and w/o MTM, removing the respective pre-training objectives; w/o Formula, which degrades the paired formulas into class labels to eliminate the underlying physical mechanism information; and Scratch (random initialization). The results are summarized in Table~\ref{tab:ablation}. While both pre-training objectives are essential, the formula-signal contrastive learning exerts a more dominant influence on the overall performance. Furthermore, the performance drop caused by removing formulas confirms the efficacy of incorporating underlying physical mechanisms, rather than relying solely on class labels.

\subsection{Scaling Study (RQ4)}

\begin{figure}[t]
    \centering
    \includegraphics[width=\columnwidth]{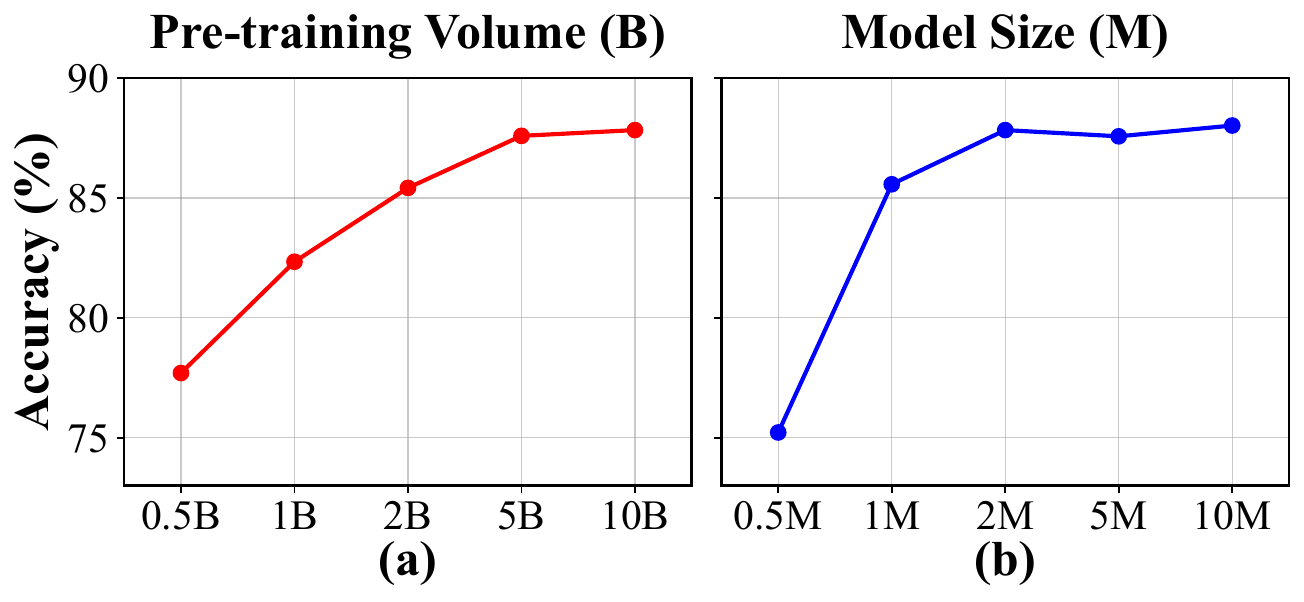}
    \caption{Scaling behaviors of PhysFD with respect to (a) pre-training data volume and (b) model size, with each evaluated while keeping the other parameter fixed.}
    \label{fig:scaling}
\end{figure}

\textbf{Data Scaling.} To investigate the scaling effect of pre-training data volume on fault diagnosis tasks, we fix the model size and configure the total number of synthesized signal time points to five gradients from 0.5B to 10B. Figure~\ref{fig:scaling}(a) demonstrates that the average accuracy monotonically increases with the amount of pre-training data, validating the scalability of physically synthesized data. The initial expansion from 0.5B to 1B leads to a sharp accuracy boost; scaling from 5B to 10B results in a modest increment, following the empirical trend of scaling laws~\citep{hestness2017deeplearning}.

\textbf{Model Scaling.} With the pre-training data volume held constant, we construct five models spanning parameters from 0.5M to 10M to compare the average accuracy across different computational capacities. Figure~\ref{fig:scaling}(b) illustrates that the average accuracy exhibits an initial increase followed by a plateau as the parameter count grows. Within the lower parameter range up to 2M, the accuracy increases significantly, whereas scaling further to 10M yields diminishing returns with minor fluctuations, reflecting that performance gains from expanding model capacity gradually reach saturation.

\subsection{Signal Fidelity Analysis (RQ5)}

\begin{figure}[t]
    \centering
    \includegraphics[width=\columnwidth]{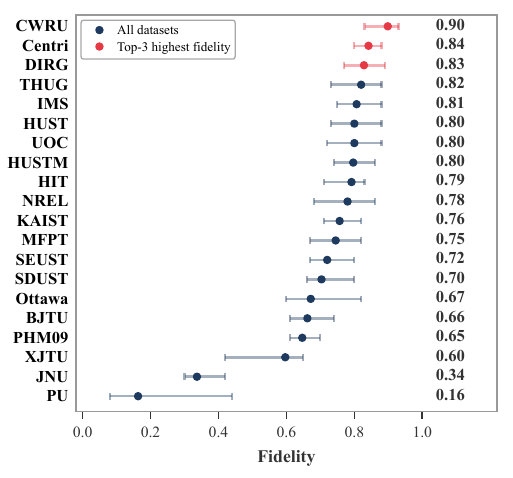}
    \caption{Quantitative evaluation of physical fidelity based on histogram overlap across 20 datasets. Dots denote the mean fidelity over six diagnostic features, with error bars indicating the min--max range. The top three highest-fidelity datasets are highlighted in red.}
    \label{fig:fidelity}
\end{figure}

For evaluating the physical fidelity of the synthetic signals, we compute diagnostic features encompassing kurtosis, skewness, crest factor, shape factor, spectral centroid, and spectral entropy to measure the time-domain impulse properties and frequency-domain energy distribution characteristics of the fault signals~\citep{caesarendra2017review}. To ensure comparability, we apply a 1024-length non-overlapping window to extract 500k samples from both real and synthetic datasets, and then standardize individual features based on their global mean and standard deviation. Using the histogram intersection metric, we quantify and visualize the feature similarity between the synthetic signals and real datasets to obtain a $[0,1]$ scaled fidelity score.

Figure~\ref{fig:fidelity} reveals that the synthetic signals maintain high fidelity in the majority of evaluation scenarios, with 14 out of the 20 datasets scoring above 0.70, while relatively lower scores are observed in only a few cases. This high level of fidelity across multiple heterogeneous sources also implies that the synthetic data distribution possesses sufficient coverage. Descriptions and fidelity results for individual features are in Appendix~F.

\section{Conclusion}
In this study, we present PhysFD, a physics-driven foundation model for fault diagnosis. By integrating analytical modeling with sampling across the physical condition space, we generate a large-scale dataset of fault signals paired with the corresponding physics-driven formulas. Building on this, we pre-train the model by jointly optimizing a signal encoder and a formula encoder via contrastive alignment and masked time-series modeling. Extensive few-shot evaluations demonstrate that PhysFD not only achieves state-of-the-art performance on existing benchmarks, but also shows that pre-training on our synthetic data surpasses that on real-world data at an equivalent scale. We hope PhysFD offers the community an alternative perspective for utilizing physics-driven synthetic data as a viable path toward developing fault diagnosis foundation models.

\textbf{Limitations.} The limitations of this work primarily center on data and resource constraints. Specifically, restricted by the total volume of available real data, the data source comparison is conducted at a single 2B scale. Likewise, since combining data scale and model capacity incurs prohibitive computational overhead, the scaling experiments only evaluate each dimension independently.

\textbf{Future Work.} We plan to apply the current physics-driven data synthesis paradigm to broader equipment categories, such as motors and engines. Another key direction is to expand the synthesis from single fault states to continuous degradation trends, where incorporating temporal dynamics enables the extension to downstream tasks such as Remaining Useful Life (RUL) prediction.

{\small
\bibliography{references}
}

\clearpage
\appendix
\section*{Appendix}

\setcounter{secnumdepth}{1}

This appendix supplements the main paper's compressed treatments with: (A) the complete signal modeling formulations employed in our models; (B) physical condition space parameters; (C) the formalization of stochastic perturbation components; (D) implementation and pre-training details for PhysFD; (E) descriptions of real-world evaluation datasets and baseline implementations; (F) complete experimental results; and (G) formula--signal illustrations.

\section{Supplementary Signal Modeling}\label{sec:appendix_modeling}

This section presents the complete signal models extending Eqs.~(1) and (9) in the main text.

\paragraph{Bearing structural response.} The structural impulse response $h(t)$ is modeled as a damped resonance, which is superposed with a secondary resonance mode excited via an independent transmission path:
\begin{equation}
h(t) = t\,e^{-\zeta \omega_n t}\sin(\omega_d t) + \rho\, t\,e^{-\zeta_2\omega_{n,2} t}\sin(\omega_{d,2}t),
\label{eq:h_primary}
\end{equation}
\begin{equation}
\omega_n = 2\pi f_n,
\label{eq:omega_n}
\end{equation}
\begin{equation}
\omega_d = \omega_n\sqrt{1-\zeta^2},
\label{eq:omega_d}
\end{equation}
where $\omega_n$ is the angular resonance frequency and $\omega_d$ is the damped angular frequency; $f_n$ and $\zeta$ are the corresponding linear resonance frequency and damping ratio, with the secondary mode computed analogously. The secondary mode's frequency and damping are expressed as ratios of the primary mode,
\begin{equation}
\omega_{n,2} = r_f\,\omega_n,
\label{eq:omega_n2}
\end{equation}
\begin{equation}
\zeta_2 = r_\zeta\,\zeta,
\label{eq:zeta_2}
\end{equation}
and $\rho$ is its relative amplitude. This single form applies uniformly across fault categories.

\paragraph{Bearing amplitude modulation.}

This section provides the extended amplitude-modulated formulations for different bearing fault types. Specifically, the outer race amplitude remains constant ($A_k = A$), consistent with the main text, since the defect position is stationary relative to the sensor. For the inner race and ball faults, the modulated amplitude $A_k$ is formulated as:
\begin{equation}
A_k = A\Bigl[1+\beta\cos(\phi_k)+a_2\cos(2\phi_k)+a_3\cos(3\phi_k)\Bigr],
\label{eq:h_harmonics}
\end{equation}
Here, the phase argument $\phi_k$ corresponds to $2\pi f_r t_k$ for inner-race faults and $\pi f_r\bigl(1-\tfrac{d}{D}\cos\alpha\bigr) t_k$ for ball faults, with $\beta$ denoting the modulation index. The coefficients of these modulation terms are designated as $a_2$ and $a_3$, with $a_3$ omitted for ball faults. In addition, since a defective rolling element may strike both the inner and outer races per revolution, the impulse repetition frequency of ball faults is set to either $f_\text{BSF}$ or $2f_\text{BSF}$, predominantly the latter.

\paragraph{Gear structural response.} The gear structural response $h_g(t)$ takes the same damped-resonance form as the bearing model, combining a primary mode with a secondary mode:
\begin{equation}
h_g(t) = t\,e^{-\zeta_g \omega_{n,g} t}\sin(\omega_{d,g} t) + \rho\, t\,e^{-\zeta_{g,2}\omega_{n,g,2} t}\sin(\omega_{d,g,2}t),
\label{eq:gear_h}
\end{equation}
with $\omega_{n,g}$ and $\omega_{d,g}$ denoting the gear's angular resonance and damped frequencies; the secondary mode follows the same form as the bearing model.

\paragraph{Gear modulation.} The amplitude and phase modulation terms $A_k(t)$ and $\varphi_k(t)$ introduced in the main paper are defined as:
\begin{equation}
A_k(t) = 1 + \beta_\text{AM}\cos(2\pi f_r t),
\label{eq:gear_am}
\end{equation}
\begin{equation}
\varphi_k(t) = \beta_\text{FM}\cos(2\pi f_r t),
\label{eq:gear_fm}
\end{equation}
where $\beta_\text{AM}$ and $\beta_\text{FM}$ denote the amplitude and phase modulation depths, and $A_p$ represents the impulse amplitude. These three parameters collectively determine the distinct gear fault configurations described in the main paper.

\begin{table*}[t]
\centering
\footnotesize
\setlength{\tabcolsep}{3pt}
\begin{tabularx}{\textwidth}{l @{\hspace{2cm}} >{\raggedright\arraybackslash}X l}
\toprule
\textbf{Parameter} & \textbf{Range} & \textbf{Applies to} \\
\midrule
\multicolumn{3}{l}{\textit{$\Theta_\text{kin}$ --- Kinematics}} \\
Rotation frequency & $f_r\sim\mathcal{U}(5,500)$~Hz & Both \\
Rolling element count & $n\sim\mathcal{U}(7,12)$ & Bearing \\
Ball diameter & $d\sim\mathcal{U}(6,13)$~mm & Bearing \\
Pitch diameter & $D\sim\mathcal{U}(35,58)$~mm & Bearing \\
Contact angle & $\alpha\sim\mathcal{U}(0^\circ,25^\circ)$ & Bearing \\
Gear tooth count & $Z\sim\mathcal{U}(20,96)$ & Gear \\
\midrule
\multicolumn{3}{l}{\textit{$\Theta_\text{struct}$ --- Structural Characteristics}} \\
Primary resonance frequency & $f_n\sim\mathcal{U}(2000,\min(10000,0.40f_s,88f_\text{fault}))$~Hz & Bearing \\
Primary resonance damping & $\zeta\sim\mathcal{U}(0.01,0.10)$ & Bearing \\
Secondary resonance frequency ratio & $r_f\sim\mathcal{U}(1.2,2.8)$ & Both \\
Secondary resonance damping ratio & $r_\zeta\sim\mathcal{U}(0.7,1.6)$ & Both \\
Secondary resonance relative amplitude & $\rho\sim\mathcal{U}(0.4,0.97)$ & Both \\
Gear structural resonance frequency & $f_{n,g}\sim\mathcal{U}(\max(200,0.5f_\text{GMF}),0.42f_s)$ & Gear \\
Gear structural resonance damping & $\zeta_g\sim\mathcal{U}(0.03,0.17)$ & Gear \\
\midrule
\multicolumn{3}{l}{\textit{$\Theta_\text{dam}$ --- Damage Severity}} \\
Inner race AM depth & $\beta\sim\mathcal{U}(0.65,0.95)$; $a_2\sim\mathcal{U}(0.15,0.35)$; $a_3\sim\mathcal{U}(0.05,0.15)$ & Bearing \\
Ball AM depth & $\beta\sim\mathcal{U}(0.55,0.92)$; $a_2\sim\mathcal{U}(0.15,0.35)$ & Bearing \\
Gear wear modulation & $\beta_\text{AM}\sim\mathcal{U}(0.25,0.65)$ & Gear \\
Gear crack modulation & $\beta_\text{FM}\sim\mathcal{U}(0.30,0.80)$; $\beta_\text{AM}\sim\mathcal{U}(0.10,0.35)$ & Gear \\
Gear missing modulation & $\beta_\text{AM}\sim\mathcal{U}(0.45,0.85)$; $\beta_\text{FM}\sim\mathcal{U}(0.10,0.35)$ & Gear \\
Gear broken modulation & $\beta_\text{AM}\sim\mathcal{U}(0.60,0.95)$; $\beta_\text{FM}\sim\mathcal{U}(0.25,0.60)$ & Gear \\
Gear crack impulse amplitude & $A_p\sim\mathcal{U}(0.30,0.70)$ & Gear \\
Gear missing impulse amplitude & $A_p\sim\mathcal{U}(0.60,1.20)$ & Gear \\
Gear broken impulse amplitude & $A_p\sim\mathcal{U}(1.20,2.50)$ & Gear \\
\midrule
\multicolumn{3}{l}{\textit{$\Theta_\text{meas}$ --- Measurement Configuration}} \\
Sampling rate & $f_s\sim\mathcal{U}(8,100)$~kHz & Both \\
Signal-to-noise ratio & $\text{SNR}\sim\mathcal{U}(-10,10)$~dB & Both \\
Background noise color & $\gamma\sim\mathcal{U}(0.5,1.8)$ & Both \\
Noise-floor resonance frequency & $f_Q\sim\mathcal{U}(200,0.40f_s)$~Hz & Both \\
Noise-floor resonance quality factor & $Q\sim\mathcal{U}(10,50)$ & Both \\
\bottomrule
\end{tabularx}

\caption{Parameter ranges and sampling distributions for the physical condition space $\Theta$, where $\mathcal{U}(a, b)$ denotes a continuous uniform distribution.}
\label{tab:theta_params}
\end{table*}

\paragraph{Measurement Process.} In practice, the signal is recorded at a finite sampling rate $f_s$ that dictates the temporal resolution. For a signal of fixed duration $T$, the resulting total number of data points, $L$, is given by:
\begin{equation}
L = f_s \times T,
\label{eq:n_samples}
\end{equation}
Consequently, rather than being explicitly expressed in the formulas, $f_s$ acts as the underlying parameter that governs the sampling process and establishes the Nyquist frequency ($f_s/2$) as the maximum frequency limit that can be faithfully reconstructed~\citep{nyquist1928certain,shannon1949communication}. The additive noise $\eta(t)$ inherent in the recorded signal is modeled as colored noise with a power-law spectral density $S(f)$, upon which a few narrowband resonance peaks $S_\text{peak}(f)$ are further superimposed:
\begin{equation}
S(f) \propto 1/f^\gamma,
\label{eq:noise_color}
\end{equation}
\begin{equation}
S_\text{peak}(f) \propto \left[\left(1-(f/f_Q)^2\right)^2 + (f/(Q f_Q))^2\right]^{-1},
\label{eq:noise_floor}
\end{equation}
where $\gamma$ is the spectral tilt exponent, and $f_Q$ and $Q$ denote the center frequency and quality factor of each peak, respectively, with a higher $Q$ value characterizing a sharper resonance. These peaks model parasitic structural resonances that are independent of the fault or gear mesh mechanisms, stemming instead from auxiliary components such as mounting brackets or sensor housings.

Unlike the additive noise $\eta(t)$ associated with the sensing assembly, the background vibration $b(t)$ represents the operational baseline exclusive to the bearing model, defined by the response function $B(f)$:
\begin{equation}
B(f) \propto \left[\left(1-(f/f_n)^2\right)^2 + (2\zeta f/f_n)^2\right]^{-1}.
\label{eq:background}
\end{equation}
Under healthy conditions, the bearing signal lacks any deterministic structural response, which renders $b(t)$ essential for modeling baseline operational vibration. In contrast, the gear model omits this term, as its meshing harmonics naturally act as a persistent deterministic carrier.

\section{Physical Condition Space Parameters}\label{sec:appendix_B}

This section defines the physical condition space $\Theta$ from the main text and provides the parameter ranges and sampling distributions from which each axis is sampled. Table~\ref{tab:theta_params} details the specific sampling ranges and applicable fault types for each parameter.

Instead of defining an unconstrained parameter grid, the boundaries of the physical condition space $\Theta$ are anchored to the operating conditions of real-world benchmarks. Specifically, referencing these benchmarks delineates the continuous ranges for the kinematic variables ($f_r$, $n$, $d$, $D$, $\alpha$, and $Z$) and signal acquisition settings ($f_s$), establishing a physically consistent parameter space for practical diagnostic applications. Similarly, the bearing damping ratios $\zeta$ and the primary resonance frequency $f_n$ are bounded in accordance with the dynamic model of Sawalhi~\citep{sawalhi2007diagnostics}, with the range of $f_n$ constrained to the same order of magnitude to ensure compatibility with the selected sampling rates. Furthermore, all frequency-related parameters are coupled to the sampling rate $f_s$ to prevent aliasing. Specifically, the upper bounds of the bearing, gear structural, and noise-floor resonance frequencies scale with $f_s$ (Table~\ref{tab:theta_params}), while the gear mesh frequency and its harmonics are similarly restricted so that every synthesized component remains below the Nyquist frequency $f_s/2$. Additionally, the signal-to-noise ratio (SNR) range is configured following Hakim et al.~\citep{hakim2022bearing} to reflect realistic noise degradation in real-world operating scenarios.

We empirically configure the remaining parameters, including secondary resonance properties ($r_f$, $r_\zeta$, $\rho$), gear structural dynamics ($f_{n,g}$, $\zeta_g$), noise-related parameters ($\gamma$, $Q$), and fault-severity modulation depths ($\beta$, $\beta_\text{AM}$, $\beta_\text{FM}$, $A_p$). Since literature provides only qualitative descriptions of these underlying phenomena~\citep{hemmer2019simulation}, their specific ranges are calibrated by combining these qualitative insights with observations from industrial field investigations.

\begin{table}[t]
\centering
\footnotesize
\begin{tabularx}{\linewidth}{l @{\hspace{0.5cm}} >{\raggedright\arraybackslash}X l}
\toprule
\textbf{Parameter} & \textbf{Range} & \textbf{Applies to} \\
\midrule
Residual strength & $\sigma_\text{res}\sim\mathcal{U}(0.05,0.40)$ & Both \\
Cyclic strength & $\sigma_\text{cyc}\sim\mathcal{U}(0.06,0.25)$ & Gear \\
Drift strength & $\sigma_\text{drift}\sim\mathcal{U}(0.05,0.30)$ & Both \\
\bottomrule
\end{tabularx}

\caption{Sampling ranges for the stochastic perturbation strength parameters.}
\label{tab:perturbation_params}
\end{table}
\section{Stochastic Perturbation}\label{sec:appendix_perturbation}

This section formalizes the stochastic perturbation components introduced in the main paper. Designed to simulate the discrepancies arising from inherent hardware and execution uncertainties, these components introduce instance-level variability even under a fixed physical configuration $\theta$.

\paragraph{Residual.} To model stochastic variations in both bearing and gear impulses, each nominal impulse response $h(t-t_k)$ is scaled by a random factor of strength $\sigma_\text{res}$:
\begin{equation}
h(t-t_k)\cdot\bigl(1+\sigma_{\text{res},k}\bigr),
\label{eq:pert_residual}
\end{equation}
where $\sigma_{\text{res},k}$ is sampled independently for each impulse $k$ from the range in Table~\ref{tab:perturbation_params}.

\paragraph{Cyclic.} This gear-specific component models inter-tooth manufacturing variations by assigning a distinct amplitude scale to each of the $Z$ teeth:
\begin{equation}
\bigl(1+\sigma_\text{cyc}\,u_{z(t)}\bigr) \cdot \cos\bigl(2\pi k f_\text{GMF}t + \varphi_k(t)\bigr), \quad u_z\sim\mathcal{N}(0,1),
\label{eq:pert_cyclic}
\end{equation}
where $z(t)=\lfloor f_\text{GMF}\,t\rfloor \bmod Z$ indexes the tooth currently in mesh and $\sigma_\text{cyc}$ controls the amplitude fluctuation intensity. Each $u_z$ is sampled once per tooth, such that every tooth maintains its own fixed scale that recurs periodically with every rotation.

\paragraph{Drift.} This component applies a continuous temporal drift across the synthesized sequence, acting on the gear amplitude modulation $A_k(t)$ (the $k$-th harmonic) and bearing impulse timing $t_k$ (the $k$-th impulse), respectively:
\begin{equation}
\begin{aligned}
A_k(t) &\cdot \left(1 + \sigma_\text{drift} \cdot \frac{t}{T}\right), \\
t_k &+ \sigma_\text{drift} \cdot \frac{t_k}{T} \cdot \frac{1}{f_\text{fault}}.
\end{aligned}
\label{eq:pert_drift}
\end{equation}
Here, $\sigma_\text{drift}$ controls the maximum drift ratio, and $f_\text{fault}$ is the predefined fault frequency. The resulting drift grows linearly across the synthesized sequence, inducing bounded yet progressive temporal fluctuations.

As shown in Table~\ref{tab:perturbation_params}, these perturbation strengths are consistently small relative to the nominal signal generation process to introduce only subtle instance-level variations without altering the deterministic fault signatures established by $\theta$.

\section{Pre-training Details}\label{sec:appendix_pretrain}

This section details the architecture and implementation of the signal-formula alignment pre-training procedure introduced in the main text.

\paragraph{Architecture.} The specific configurations of the signal encoder and formula encoder are provided in Table~\ref{tab:pretrain_arch}.

\begin{table}[t]
\centering
\footnotesize
\begin{tabular}{lcccc}
\toprule
\textbf{Encoder} & \textbf{Layers} & $d_\text{model}$ & $d_\text{ff}$ & \textbf{Params} \\
\midrule
Signal Encoder & 6 & 168 & 672 & 2M \\
Formula Encoder & 6 & 768 & 3072 & 66M \\
\bottomrule
\end{tabular}

\caption{Model architecture of the signal and formula encoders.}
\label{tab:pretrain_arch}
\end{table}

\paragraph{Implementation Details.} The total pre-training loss balances the MTM and contrastive objectives by assigning a weight of $\lambda = 0.5$ to the MTM term. The contrastive objective employs a temperature $\tau$ of $0.07$, and the momentum-updated encoders use a momentum coefficient $m$ of $0.995$. We optimize the model using AdamW with a peak learning rate of $2 \times 10^{-4}$ and a weight decay of $1 \times 10^{-4}$ ($\beta_1 = 0.9, \beta_2 = 0.999$) under a OneCycle schedule. The model is trained for 50 epochs using a batch size of 256 on a single NVIDIA A100 GPU.

\section{Evaluation Setup}\label{sec:appendix_eval_setup}

This section describes the real-world evaluation datasets and the baseline implementation details used in the downstream few-shot fault diagnosis experiments.

\subsection{Real-World Datasets}

\paragraph{Bearing.}
\begin{itemize}
\item \textbf{CWRU} contains bearing test rig signals captured via the drive-end accelerometer. Artificial defects at four discrete severities from 0.007 to 0.028~in are seeded on the outer race, inner race, and ball across four load levels up to 3~hp.
\item \textbf{DIRG} utilizes a roller bearing rig sampled at 51.2~kHz. It evaluates artificial inner-race and ball defects across three severities (150, 250, and 450~$\mu$m) under six discrete shaft speeds up to 500~Hz and four specific radial loads of 0, 1000, 1400, and 1800~N.
\item \textbf{HIT} is recorded on an aero-engine inter-shaft bearing rig at a sampling frequency of 25~kHz. It covers healthy conditions and artificial inner-race and outer-race faults across 28 discrete operational configurations, with low-pressure rotor speeds ranging from 16.7 to 100~Hz and inter-rotor speed ratios from 1.2 to 1.8.
\item \textbf{IMS} originates from a run-to-failure experiment under a 6000~lb radial load at a constant speed of 33.3~Hz, sampled at 20~kHz. The dataset provides healthy and faulty segments covering inner-race, outer-race, and ball faults extracted from natural degradation.
\item \textbf{JNU} comprises data from a bearing test rig sampled at 50~kHz across three shaft speeds of 10.0, 13.3, and 16.7~Hz. It features artificial notches measuring 0.3 by 0.05~mm on the inner race, outer race, and ball to simulate faults.
\item \textbf{KAIST} is sampled at a frequency of 25.6~kHz. It covers healthy conditions and artificial ball, inner-race, and outer-race faults across crack depths of 0.3, 1.0, and 3.0~mm, evaluated under a constant speed of 50.2~Hz and a variable-speed profile from 11.3 to 41.0~Hz.
\item \textbf{MFPT} evaluates healthy conditions and artificial inner-race and outer-race faults at a constant shaft speed of 25~Hz. The dataset incorporates sampling rates of 48.8 and 97.7~kHz.
\item \textbf{Ottawa} gathers vibration signals at a sampling frequency of 200~kHz under time-varying shaft speeds from 14 to 30~Hz. It encompasses healthy conditions and artificial inner-race and outer-race faults across four distinct speed-ramp profiles.
\item \textbf{PU} dataset comprises bearing vibration signals sampled at 64~kHz, featuring artificial inner and outer race damage. The dataset covers vibration data across four standard operating conditions: 25.0~Hz/0.7~Nm/1000~N, 15.0~Hz/0.7~Nm/1000~N, 25.0~Hz/0.1~Nm/1000~N, and 25.0~Hz/0.7~Nm/400~N.
\item \textbf{XJTU-SY} provides run-to-failure vibration data sampled at 25.6~kHz across three standard operating conditions: 35~Hz/12~kN, 37.5~Hz/11~kN, and 40~Hz/10~kN. The dataset covers healthy, inner-race, and outer-race faults resulting from natural degradation.
\end{itemize}

\paragraph{Gear.}
\begin{itemize}
\item \textbf{BJTU} is collected from a wind-turbine planetary gearbox test rig, containing artificial sun-gear faults including broken, missing, and worn teeth as well as cracks. The vibration data is recorded at a sampling frequency of 48~kHz across eight discrete rotation speeds from 20 to 55~Hz.
\item \textbf{PHM2009} originates from a fixed-axis industrial gearbox test rig sampled at 66.67~kHz. It incorporates vibration signals under healthy conditions and artificial broken-tooth and chipped-tooth faults across five discrete shaft speeds (30, 35, 40, 45, and 50~Hz).
\item \textbf{THUG} is derived from a Tsinghua University gearbox test bench featuring artificial faults including pitting, wear, tooth break, crack, and missing tooth across three severities classified as light, medium, and heavy. The vibration data is recorded at a sampling frequency of 12.8~kHz across three rotation speeds of 16.7, 33.3, and 50.0~Hz.
\item \textbf{UOC} contains a University of Connecticut two-stage spur gearbox benchmark with artificial faults including missing tooth, root crack, spalling, and chipping. The dataset covers five severity levels for the chipping fault, with all vibration data recorded at a sampling frequency of 20~kHz.
\item \textbf{NREL} is collected from a wind-turbine planetary gearbox sampled at fixed 40~kHz. It contains vibration data for both healthy and in-service damaged gearboxes, with the latter experiencing oil-loss induced scuffing, overheating, and fretting corrosion while operating at a nominal shaft speed of 30.0~Hz.
\end{itemize}

\paragraph{Bearing-Gear Hybrid.}
\begin{itemize}
\item \textbf{HUST} is recorded at a sampling frequency of 25.6~kHz. Its bearing subset covers healthy conditions and artificial ball, inner-race, outer-race, and combined inner-and-outer-race faults tested at ten discrete shaft speeds from 20 to 80~Hz. The gear subset evaluates healthy conditions and artificial broken-tooth and missing-tooth faults under five discrete speeds between 20 and 40~Hz.
\item \textbf{SEUST} is sampled at 5120~Hz under two distinct shaft speeds: 20.0~Hz and 30.0~Hz. Its bearing subset covers healthy conditions and artificial ball, inner-race, outer-race, and combined inner-and-outer-race faults, while the gear subset encompasses healthy conditions and artificial chipped-tooth, missing-tooth, root-crack, and surface-wear faults.
\item \textbf{SDUST} is recorded at 25.6~kHz. Its bearing subset covers healthy conditions and artificial inner-race, outer-race, and ball faults under multiple steady and dynamic speed conditions. The corresponding gear subset evaluates healthy conditions and artificial fracture, pitting, and wear faults within a planetary gearbox under both fixed and fluctuating speeds.
\end{itemize}

\paragraph{Pump.}
\begin{itemize}
\item \textbf{Centrifugal} (self-collected) focuses on an overhung centrifugal pump test rig sampled at a fixed frequency of 32.768~kHz under operating speeds of 12.4 and 24.8~Hz. It encompasses seven fault categories, including healthy conditions, artificial inner-race, outer-race, and ball faults, shaft looseness, rotor unbalance, and rotor rub.
\end{itemize}

\paragraph{Motor.}
\begin{itemize}
\item \textbf{HUST-Motor} is an induction-motor dataset recorded at a sampling frequency of 25.6~kHz across four drive frequencies of 5, 10, 20, and 30~Hz. It covers healthy conditions and artificial bearing-fault, rotor-bow, broken-rotor-bar, misalignment, and unbalance conditions.
\end{itemize}

\begin{figure}[t]
\centering
\includegraphics[width=\columnwidth]{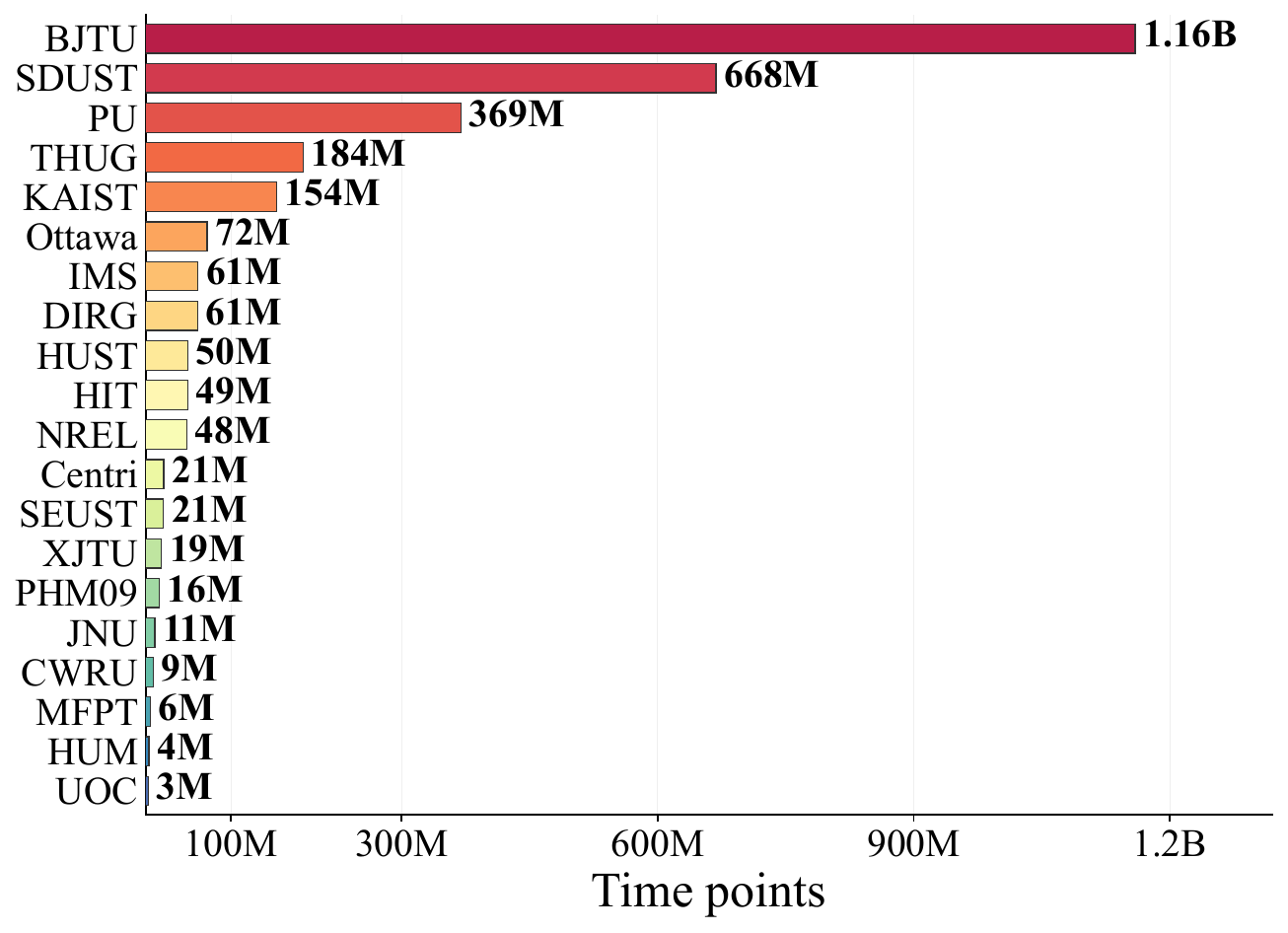}
\caption{Data volume distribution across the 20 real-world vibration datasets, sorted in descending order of total time points.}
\label{fig:imbalance}
\end{figure}

Analysis of these 20 datasets highlights three consistent patterns. First, there is a pronounced volume imbalance across the curated vibration benchmarks. As shown in Figure~\ref{fig:imbalance}, the three largest datasets account for approximately 73\% of the total time points, with the single largest dataset (BJTU) containing roughly 344 times more points than the smallest (UOC). Second, most datasets are restricted to discrete operational configurations instead of covering a continuous condition space. Finally, as most datasets rely on artificially seeded damage or running components to failure, data acquisition is largely destructive. These findings fully substantiate the three limitations of real-world data raised in the main paper.

\subsection{Baseline Implementation}

\paragraph{FD-Specific Models.}
\begin{itemize}
\item \textbf{WDCNN} utilizes a wide-kernel first layer to attenuate high-frequency noise, followed by multiple narrower convolutional blocks for hierarchical feature extraction and a fully-connected classification head.
\item \textbf{QCNN} implements a structural transition from an initial wide-kernel layer to subsequent narrower convolutional blocks, replacing standard linear convolutions with quadratic-form variants to yield enhanced nonlinear representations within identical receptive fields.
\item \textbf{BearingFM} employs fault-mechanism-guided envelope spectrum augmentation for contrastive pre-training; owing to unavailable official weights, we train its convolutional backbone from scratch under our few-shot protocol.
\item \textbf{BearLLM} unifies multi-rate vibration signals via frequency-aligning, health-subtracting discrete cosine normalization followed by a multi-scale feature extractor. As its LLM component is dedicated to explanation, we retain this extraction encoder for diagnosis.
\item \textbf{FD-MVLLM} reprograms dual-modal vibration features of raw signals and time--frequency spectrograms into the embedding space of a GPT-2 backbone via cross-attention against learned text prototypes, while adapting the backbone using LoRA.
\end{itemize}

\paragraph{TS Foundation Models.}
\begin{itemize}
\item \textbf{MOMENT} is a Transformer encoder pre-trained via masked reconstruction on the Time Series Pile.
\item \textbf{UniTS} unifies diverse time-series tasks via task tokenization and a unified masked-reconstruction pre-training objective.
\item \textbf{NuTime} decouples each time-series window into a normalized shape alongside numerically multi-scaled embeddings of its mean and standard deviation, pre-trained via a BYOL self-supervised objective.
\item \textbf{UniShape} aggregates multi-scale subsequences into class tokens via a shape-aware adapter, pre-trained using a prototype-based contrastive objective across instance and shape levels.
\end{itemize}
For all four TS foundation models, we load their officially released checkpoints and fine-tune them on each downstream dataset.

\section{Complete Results}\label{sec:appendix_full_results}

This section presents the complete results supporting the main text, covering detailed performance across shots, pre-training data source comparisons, and fidelity analysis for individual features.

\subsection{Main Results}
Tables~\ref{tab:full_results_k1}--\ref{tab:full_results_k5} report the complete few-shot fault diagnosis results corresponding to the main text.

\begin{table*}[t]
\centering
{\footnotesize
\setlength{\tabcolsep}{0.3mm}
\newcolumntype{Y}{>{\centering\arraybackslash}X}
\begin{tabularx}{\textwidth}{l|YY|YY|YY|YY|YY|YY|YY|YY|YY|YY}
\toprule
\multirow{2}{*}{\textbf{Dataset}} & \multicolumn{2}{c|}{WDCNN} & \multicolumn{2}{c|}{QCNN} & \multicolumn{2}{c|}{BearingFM} & \multicolumn{2}{c|}{BearLLM} & \multicolumn{2}{c|}{UniTS} & \multicolumn{2}{c|}{FDMVLLM} & \multicolumn{2}{c|}{MOMENT} & \multicolumn{2}{c|}{NuTime} & \multicolumn{2}{c|}{UniShape} & \multicolumn{2}{c}{\textbf{Ours}} \\
\cmidrule(lr){2-3} \cmidrule(lr){4-5} \cmidrule(lr){6-7} \cmidrule(lr){8-9} \cmidrule(lr){10-11} \cmidrule(lr){12-13} \cmidrule(lr){14-15} \cmidrule(lr){16-17} \cmidrule(lr){18-19} \cmidrule(lr){20-21}
 & F1 & Acc & F1 & Acc & F1 & Acc & F1 & Acc & F1 & Acc & F1 & Acc & F1 & Acc & F1 & Acc & F1 & Acc & F1 & Acc \\
\midrule
BJTU & 18.2 & 20.1 & 30.4 & 37.7 & 37.1 & 41.3 & 35.6 & 39.0 & 30.5 & 38.2 & 32.7 & 39.1 & 37.1 & 38.5 & \underline{49.6} & 50.4 & 45.4 & \underline{51.1} & \textbf{76.8} & \textbf{77.0} \\
Centri & 14.3 & 15.3 & 22.5 & 25.6 & 23.0 & 28.2 & 29.0 & 32.0 & 17.5 & 19.7 & 22.4 & 26.2 & 37.3 & 44.9 & 48.9 & 51.8 & \underline{49.3} & \underline{55.1} & \textbf{82.3} & \textbf{83.0} \\
CWRU & 29.9 & 31.6 & 34.9 & 42.2 & 28.3 & 36.1 & 63.2 & 64.5 & 79.4 & 79.7 & 83.0 & 83.2 & 85.4 & 85.7 & \underline{88.2} & \underline{88.3} & 86.8 & 87.2 & \textbf{98.4} & \textbf{98.5} \\
DIRG & 33.4 & 35.1 & 34.0 & 38.3 & 38.8 & 42.7 & 28.4 & 35.5 & 44.2 & 45.1 & 51.5 & 54.4 & 42.6 & 48.9 & \underline{68.9} & \underline{69.9} & 55.6 & 58.0 & \textbf{73.4} & \textbf{75.6} \\
HIT & 36.4 & 36.7 & 47.4 & 54.9 & 37.1 & 45.2 & 53.9 & 59.7 & 33.6 & 40.4 & 37.9 & 45.1 & \underline{77.7} & \underline{78.5} & 66.0 & 68.0 & 63.3 & 66.0 & \textbf{100.0} & \textbf{100.0} \\
HUST & 31.3 & 33.7 & 35.4 & 36.5 & 28.3 & 36.0 & 41.3 & 42.7 & 28.9 & 39.6 & 38.7 & 44.9 & 50.4 & 52.3 & \underline{57.3} & \underline{62.1} & 50.9 & 52.9 & \textbf{83.4} & \textbf{83.7} \\
HUSTM & 18.3 & 21.1 & 22.7 & 24.7 & 14.0 & 20.8 & 31.2 & 34.6 & 18.2 & 23.9 & 17.3 & 24.5 & 38.6 & 42.6 & 38.5 & 41.1 & \underline{45.0} & \underline{49.2} & \textbf{73.9} & \textbf{74.4} \\
IMS & 38.1 & 44.1 & 33.6 & 37.1 & 39.5 & 45.1 & 34.5 & 36.7 & 41.3 & 48.6 & 49.2 & 55.6 & 62.3 & 62.9 & \underline{83.2} & \underline{83.2} & 70.9 & 73.7 & \textbf{99.5} & \textbf{99.5} \\
JNU & 24.9 & 26.0 & 30.1 & 38.3 & 43.8 & 52.7 & 32.6 & 34.5 & 30.9 & 37.6 & 31.6 & 40.3 & 35.9 & 44.7 & 54.3 & 57.4 & \underline{54.8} & \underline{60.3} & \textbf{84.4} & \textbf{84.7} \\
KAIST & 30.5 & 32.0 & 31.9 & 35.8 & 28.8 & 37.5 & 34.5 & 37.0 & 36.5 & 44.5 & 40.9 & 46.5 & 39.7 & 43.8 & \underline{60.2} & \underline{63.1} & 56.6 & 61.2 & \textbf{64.7} & \textbf{67.2} \\
MFPT & 32.8 & 35.4 & 38.7 & 47.2 & 31.6 & 40.6 & 37.6 & 41.9 & 40.8 & 46.4 & 56.3 & 59.4 & 78.1 & 78.2 & \underline{87.7} & \underline{88.5} & 67.0 & 67.1 & \textbf{92.1} & \textbf{92.2} \\
NREL & 37.8 & 40.0 & 39.5 & 43.2 & 37.2 & 39.9 & 56.9 & 59.5 & 62.7 & 65.9 & 61.8 & 63.6 & 78.6 & 79.4 & \underline{88.4} & \underline{88.5} & 84.1 & 84.9 & \textbf{100.0} & \textbf{100.0} \\
Ottawa & 33.1 & 37.7 & 32.8 & 39.1 & 39.3 & 47.7 & 25.1 & 32.7 & 56.5 & 63.6 & 59.9 & 63.0 & \underline{61.8} & \textbf{67.9} & 54.0 & 54.1 & 55.3 & 60.1 & \textbf{63.5} & \underline{64.3} \\
PHM09 & 27.3 & 35.2 & 26.2 & 33.5 & 26.7 & 36.2 & 35.6 & 40.5 & 28.7 & 36.5 & 37.1 & 42.5 & 50.9 & 55.4 & 46.9 & 47.1 & \underline{57.2} & \underline{57.8} & \textbf{60.8} & \textbf{60.8} \\
PU & 37.3 & 37.4 & 40.1 & 46.1 & 28.9 & 36.1 & 36.0 & 39.9 & 38.5 & 42.3 & 40.3 & 44.1 & 49.3 & 49.8 & \underline{58.2} & \underline{58.8} & 52.8 & 56.1 & \textbf{66.3} & \textbf{67.4} \\
SDUST & 24.7 & 27.7 & 23.6 & 29.6 & 32.7 & 36.6 & 29.8 & 32.2 & 42.0 & 46.4 & 37.2 & 43.1 & 42.0 & 42.8 & \underline{51.9} & 52.5 & 51.2 & \underline{54.9} & \textbf{69.9} & \textbf{70.1} \\
SEUST & 23.4 & 26.4 & 25.9 & 28.8 & 20.5 & 27.7 & 18.2 & 24.9 & 15.0 & 23.7 & 29.9 & 38.6 & 37.5 & 44.8 & 46.1 & 46.3 & \underline{57.1} & \underline{57.5} & \textbf{78.9} & \textbf{80.2} \\
THUG & 22.9 & 26.0 & 24.1 & 28.2 & 19.5 & 27.6 & 22.6 & 27.3 & 28.8 & 34.1 & 34.5 & 36.5 & 36.2 & 41.2 & 45.6 & 49.3 & \underline{51.9} & \underline{53.4} & \textbf{68.9} & \textbf{69.3} \\
UOC & 13.3 & 13.5 & 17.4 & 18.3 & 19.5 & 20.4 & 17.5 & 19.8 & 10.5 & 14.6 & 10.7 & 17.0 & 15.5 & 26.7 & \underline{45.3} & \underline{45.5} & 39.3 & 40.9 & \textbf{73.8} & \textbf{74.2} \\
XJTU & 34.2 & 36.0 & 33.9 & 46.9 & 55.6 & 58.5 & 53.7 & 59.4 & 62.7 & 71.2 & 72.9 & 76.6 & 94.4 & 94.4 & \textbf{100.0} & \textbf{100.0} & \underline{99.0} & \underline{99.0} & \textbf{100.0} & \textbf{100.0} \\
\midrule
\textbf{Average} & 28.1 & 30.6 & 31.3 & 36.6 & 31.5 & 37.8 & 35.9 & 39.7 & 37.4 & 43.1 & 42.3 & 47.2 & 52.6 & 56.2 & 62.0 & 63.3 & 59.7 & 62.3 & \textbf{80.5} & \textbf{81.1} \\
\bottomrule
\end{tabularx}
}

\caption{Complete 1-shot fault diagnosis results (F1 score and accuracy, \%). Best results are \textbf{bolded}, and second-best are \underline{underlined}.}
\label{tab:full_results_k1}
\end{table*}

\begin{table*}[t]
\centering
{\footnotesize
\setlength{\tabcolsep}{0.3mm}
\newcolumntype{Y}{>{\centering\arraybackslash}X}
\begin{tabularx}{\textwidth}{l|YY|YY|YY|YY|YY|YY|YY|YY|YY|YY}
\toprule
\multirow{2}{*}{\textbf{Dataset}} & \multicolumn{2}{c|}{WDCNN} & \multicolumn{2}{c|}{QCNN} & \multicolumn{2}{c|}{BearingFM} & \multicolumn{2}{c|}{BearLLM} & \multicolumn{2}{c|}{UniTS} & \multicolumn{2}{c|}{FDMVLLM} & \multicolumn{2}{c|}{MOMENT} & \multicolumn{2}{c|}{NuTime} & \multicolumn{2}{c|}{UniShape} & \multicolumn{2}{c}{\textbf{Ours}} \\
\cmidrule(lr){2-3} \cmidrule(lr){4-5} \cmidrule(lr){6-7} \cmidrule(lr){8-9} \cmidrule(lr){10-11} \cmidrule(lr){12-13} \cmidrule(lr){14-15} \cmidrule(lr){16-17} \cmidrule(lr){18-19} \cmidrule(lr){20-21}
 & F1 & Acc & F1 & Acc & F1 & Acc & F1 & Acc & F1 & Acc & F1 & Acc & F1 & Acc & F1 & Acc & F1 & Acc & F1 & Acc \\
\midrule
BJTU & 20.7 & 21.9 & 36.1 & 41.3 & 37.2 & 41.3 & 38.2 & 41.7 & 30.8 & 38.5 & 37.2 & 46.6 & 37.1 & 38.7 & \underline{55.6} & 55.8 & 51.1 & \underline{56.4} & \textbf{88.6} & \textbf{88.7} \\
Centri & 16.7 & 17.1 & 22.5 & 25.6 & 33.9 & 34.6 & 33.5 & 36.9 & 28.9 & 30.4 & 26.4 & 32.3 & 52.0 & 55.4 & 57.4 & 59.4 & \underline{57.9} & \underline{63.7} & \textbf{90.7} & \textbf{90.8} \\
CWRU & 31.7 & 34.7 & 44.1 & 45.2 & 48.2 & 57.2 & 80.5 & 81.0 & 85.4 & 85.5 & 83.4 & 84.9 & 86.5 & 86.9 & 93.4 & 93.4 & \underline{93.6} & \underline{93.9} & \textbf{98.6} & \textbf{98.6} \\
DIRG & 35.7 & 35.9 & 48.4 & 48.9 & 45.1 & 47.6 & 37.7 & 44.0 & 49.1 & 52.2 & 51.5 & 55.4 & 45.4 & 50.8 & \underline{73.4} & \underline{73.7} & 72.4 & 73.5 & \textbf{88.2} & \textbf{89.9} \\
HIT & 39.5 & 39.9 & 50.3 & 56.8 & 41.7 & 49.2 & 59.2 & 61.7 & 40.0 & 43.7 & 45.2 & 48.6 & \underline{80.7} & 81.7 & 77.7 & 77.8 & 79.7 & \underline{82.8} & \textbf{100.0} & \textbf{100.0} \\
HUST & 31.9 & 34.4 & 35.8 & 37.4 & 40.5 & 43.6 & 52.5 & 53.3 & 40.6 & 44.1 & 45.3 & 48.9 & 64.8 & \underline{66.1} & \underline{65.1} & 65.2 & 58.4 & 60.9 & \textbf{92.9} & \textbf{93.2} \\
HUSTM & 20.3 & 23.0 & 25.7 & 28.9 & 19.7 & 24.9 & 32.5 & 34.7 & 24.7 & 26.3 & 19.8 & 27.5 & 39.0 & 44.2 & 54.1 & 55.8 & \underline{63.8} & \underline{67.0} & \textbf{81.3} & \textbf{81.7} \\
IMS & 46.3 & 49.7 & 33.6 & 38.2 & 60.8 & 63.8 & 54.6 & 58.1 & 56.2 & 63.3 & 49.2 & 56.5 & 64.1 & 66.0 & \underline{88.6} & \underline{88.6} & 78.1 & 80.1 & \textbf{99.8} & \textbf{99.8} \\
JNU & 25.9 & 26.3 & 51.9 & 59.3 & 43.9 & 53.2 & 37.8 & 40.5 & 45.5 & 52.9 & 36.8 & 40.6 & 50.7 & 52.3 & 63.8 & 66.9 & \underline{66.8} & \underline{69.8} & \textbf{91.2} & \textbf{91.2} \\
KAIST & 30.6 & 34.3 & 44.4 & 49.8 & 33.5 & 43.1 & 38.7 & 39.3 & 46.6 & 54.2 & 40.9 & 46.9 & 39.7 & 44.8 & 62.1 & \underline{66.6} & \underline{62.4} & 65.4 & \textbf{79.6} & \textbf{79.7} \\
MFPT & 33.2 & 36.0 & 49.9 & 53.2 & 46.4 & 48.1 & 58.5 & 63.1 & 54.5 & 61.8 & 63.3 & 67.5 & 79.0 & 79.9 & \underline{88.9} & \underline{89.8} & 88.4 & 88.5 & \textbf{98.1} & \textbf{98.2} \\
NREL & 56.4 & 60.7 & 57.8 & 60.3 & 60.3 & 61.1 & 70.6 & 73.1 & 68.1 & 71.1 & 61.9 & 64.3 & 79.6 & 80.5 & \underline{93.5} & \underline{93.6} & 90.6 & 91.4 & \textbf{100.0} & \textbf{100.0} \\
Ottawa & 47.7 & 48.9 & 39.8 & 47.6 & 43.2 & 50.8 & 39.8 & 39.9 & 67.4 & \underline{70.9} & 60.0 & 68.2 & \textbf{73.9} & \textbf{76.0} & 56.7 & 56.7 & 60.1 & 62.2 & \underline{68.8} & \underline{70.9} \\
PHM09 & 27.3 & 35.5 & 27.2 & 33.6 & 37.6 & 41.7 & 41.2 & 44.2 & 36.6 & 41.0 & 37.7 & 43.8 & 60.6 & 61.9 & 54.1 & 54.9 & \underline{69.1} & \underline{70.4} & \textbf{76.2} & \textbf{76.4} \\
PU & 37.3 & 39.2 & 41.8 & 48.3 & 43.1 & 48.7 & 49.6 & 50.4 & 48.1 & 50.1 & 46.3 & 48.8 & 49.3 & 51.5 & \underline{61.9} & 62.2 & 61.3 & \underline{63.9} & \textbf{75.2} & \textbf{75.7} \\
SDUST & 29.1 & 29.4 & 32.0 & 39.6 & 33.0 & 39.3 & 41.5 & 45.7 & 48.7 & 53.2 & 41.2 & 46.3 & 51.2 & 54.0 & 58.4 & 59.2 & \underline{63.2} & \underline{63.7} & \textbf{85.8} & \textbf{85.8} \\
SEUST & 24.9 & 27.3 & 26.2 & 31.0 & 39.5 & 42.5 & 33.3 & 38.5 & 30.3 & 38.9 & 33.0 & 38.9 & 42.7 & 48.6 & 58.5 & 58.8 & \underline{65.4} & \underline{65.9} & \textbf{89.2} & \textbf{89.4} \\
THUG & 22.9 & 26.3 & 24.1 & 28.3 & 30.7 & 31.9 & 26.8 & 30.2 & 37.0 & 38.2 & 35.0 & 37.6 & 43.1 & 46.1 & 52.6 & 57.7 & \underline{61.6} & \underline{64.9} & \textbf{86.3} & \textbf{87.2} \\
UOC & 13.3 & 14.5 & 17.4 & 19.8 & 22.8 & 23.5 & 24.2 & 24.4 & 12.7 & 19.2 & 13.5 & 21.1 & 22.6 & 30.8 & \underline{51.3} & 51.5 & 50.9 & \underline{52.4} & \textbf{93.5} & \textbf{93.6} \\
XJTU & 36.6 & 36.7 & 50.6 & 58.5 & 68.1 & 70.6 & 70.5 & 71.0 & 76.3 & 78.9 & 73.9 & 79.3 & 99.0 & 99.0 & \textbf{100.0} & \textbf{100.0} & \underline{99.9} & \underline{99.9} & \textbf{100.0} & \textbf{100.0} \\
\midrule
\textbf{Average} & 31.4 & 33.6 & 38.0 & 42.6 & 41.5 & 45.8 & 46.1 & 48.6 & 46.4 & 50.7 & 45.1 & 50.2 & 58.0 & 60.8 & 68.4 & 69.4 & 69.7 & 71.8 & \textbf{89.2} & \textbf{89.5} \\
\bottomrule
\end{tabularx}
}

\caption{Complete 3-shot fault diagnosis results (F1 score and accuracy, \%). Best results are \textbf{bolded}, and second-best are \underline{underlined}.}
\label{tab:full_results_k3}
\end{table*}

\begin{table*}[t]
\centering
{\footnotesize
\setlength{\tabcolsep}{0.3mm}
\newcolumntype{Y}{>{\centering\arraybackslash}X}
\begin{tabularx}{\textwidth}{l|YY|YY|YY|YY|YY|YY|YY|YY|YY|YY}
\toprule
\multirow{2}{*}{\textbf{Dataset}} & \multicolumn{2}{c|}{WDCNN} & \multicolumn{2}{c|}{QCNN} & \multicolumn{2}{c|}{BearingFM} & \multicolumn{2}{c|}{BearLLM} & \multicolumn{2}{c|}{UniTS} & \multicolumn{2}{c|}{FDMVLLM} & \multicolumn{2}{c|}{MOMENT} & \multicolumn{2}{c|}{NuTime} & \multicolumn{2}{c|}{UniShape} & \multicolumn{2}{c}{\textbf{Ours}} \\
\cmidrule(lr){2-3} \cmidrule(lr){4-5} \cmidrule(lr){6-7} \cmidrule(lr){8-9} \cmidrule(lr){10-11} \cmidrule(lr){12-13} \cmidrule(lr){14-15} \cmidrule(lr){16-17} \cmidrule(lr){18-19} \cmidrule(lr){20-21}
 & F1 & Acc & F1 & Acc & F1 & Acc & F1 & Acc & F1 & Acc & F1 & Acc & F1 & Acc & F1 & Acc & F1 & Acc & F1 & Acc \\
\midrule
BJTU & 23.7 & 24.9 & 40.9 & 43.8 & 41.5 & 44.5 & 39.8 & 43.7 & 41.8 & 46.5 & 38.0 & 47.3 & 47.6 & 49.7 & 65.1 & 65.4 & \underline{67.9} & \underline{72.5} & \textbf{92.6} & \textbf{92.6} \\
Centri & 16.9 & 17.1 & 31.8 & 34.5 & 40.6 & 42.2 & 37.7 & 39.4 & 36.7 & 38.1 & 37.6 & 42.6 & \underline{69.1} & \underline{71.3} & 62.3 & 62.8 & 63.8 & 69.0 & \textbf{95.8} & \textbf{95.9} \\
CWRU & 31.7 & 34.8 & 54.7 & 61.8 & 62.1 & 63.9 & 83.7 & 86.1 & 89.3 & 89.8 & 95.5 & \underline{95.9} & 87.3 & 87.5 & 93.9 & 94.3 & \underline{95.6} & 95.8 & \textbf{98.7} & \textbf{98.7} \\
DIRG & 36.0 & 36.1 & 48.7 & 49.0 & 45.1 & 47.7 & 44.6 & 49.8 & 55.2 & 55.7 & 51.5 & 56.1 & 49.7 & 52.7 & \underline{76.9} & 77.8 & 76.3 & \underline{78.2} & \textbf{94.6} & \textbf{96.4} \\
HIT & 41.1 & 41.6 & 50.4 & 56.9 & 55.0 & 56.5 & 70.8 & 72.4 & 49.4 & 52.1 & 50.4 & 53.0 & 84.6 & 85.5 & 81.9 & 82.2 & \underline{90.1} & \underline{90.6} & \textbf{100.0} & \textbf{100.0} \\
HUST & 32.2 & 34.5 & 37.7 & 38.3 & 42.6 & 46.7 & 57.7 & 59.1 & 48.1 & 52.6 & 54.3 & 58.9 & 67.7 & 68.2 & \underline{71.1} & \underline{71.3} & 68.0 & 69.2 & \textbf{93.9} & \textbf{94.3} \\
HUSTM & 24.9 & 25.8 & 25.7 & 28.9 & 27.8 & 30.5 & 40.1 & 40.5 & 33.3 & 34.1 & 22.3 & 28.7 & 55.6 & 56.6 & 55.0 & 59.1 & \underline{69.1} & \underline{71.3} & \textbf{92.6} & \textbf{92.6} \\
IMS & 49.1 & 52.6 & 35.7 & 41.0 & 72.8 & 73.2 & 63.9 & 65.4 & 67.2 & 73.5 & 59.7 & 68.2 & 68.1 & 69.1 & \underline{89.5} & \underline{89.5} & 88.3 & 88.6 & \textbf{99.8} & \textbf{99.8} \\
JNU & 25.9 & 26.3 & 69.2 & 76.7 & 55.4 & 62.4 & 38.5 & 40.8 & 45.7 & 52.9 & 39.3 & 44.5 & 58.8 & 59.9 & 73.3 & 76.4 & \underline{77.9} & \underline{78.4} & \textbf{92.5} & \textbf{92.6} \\
KAIST & 34.9 & 37.2 & 62.3 & 65.3 & 44.2 & 49.0 & 38.7 & 39.5 & 56.7 & 63.0 & 43.0 & 48.8 & 42.4 & 45.8 & \underline{64.3} & \underline{68.6} & 62.5 & 67.5 & \textbf{83.4} & \textbf{83.8} \\
MFPT & 33.6 & 36.9 & 60.8 & 60.9 & 46.5 & 48.4 & 73.4 & 74.4 & 64.9 & 67.3 & 67.3 & 69.0 & 89.7 & 90.0 & 89.8 & 91.1 & \underline{94.4} & \underline{95.5} & \textbf{98.7} & \textbf{98.8} \\
NREL & 61.4 & 65.7 & 74.3 & 76.8 & 68.1 & 70.3 & 74.7 & 76.8 & 70.8 & 73.9 & 72.2 & 74.9 & 80.3 & 81.0 & \underline{94.1} & \underline{94.5} & 92.6 & 93.4 & \textbf{100.0} & \textbf{100.0} \\
Ottawa & 49.0 & 53.9 & 42.3 & 48.9 & 45.6 & 55.1 & 39.8 & 42.0 & 77.1 & 78.2 & 61.6 & 69.2 & \textbf{79.8} & \textbf{80.5} & 63.5 & 64.4 & 65.2 & 66.4 & \underline{77.7} & \underline{78.4} \\
PHM09 & 30.0 & 36.4 & 29.1 & 33.7 & 44.3 & 45.4 & 45.3 & 45.8 & 44.5 & 46.4 & 38.3 & 43.9 & 66.4 & 66.6 & 57.2 & 57.3 & \underline{69.2} & \underline{70.4} & \textbf{81.4} & \textbf{81.8} \\
PU & 38.2 & 40.1 & 59.1 & 64.9 & 43.9 & 49.0 & 55.7 & 56.1 & 48.1 & 51.0 & 58.0 & 60.7 & 58.9 & 59.2 & 62.0 & 62.3 & \underline{65.9} & \underline{68.4} & \textbf{77.8} & \textbf{78.9} \\
SDUST & 29.3 & 29.6 & 49.1 & 56.2 & 39.3 & 44.1 & 41.5 & 45.7 & 48.8 & 53.4 & 46.4 & 52.2 & 54.5 & 55.4 & 65.1 & 65.3 & \underline{73.1} & \underline{74.9} & \textbf{93.0} & \textbf{93.1} \\
SEUST & 24.9 & 27.3 & 26.5 & 32.6 & 42.3 & 46.8 & 42.4 & 45.8 & 38.7 & 42.7 & 44.8 & 50.3 & 42.8 & 51.2 & 64.7 & 65.0 & \underline{73.1} & \underline{73.4} & \textbf{90.5} & \textbf{90.8} \\
THUG & 25.3 & 26.9 & 27.1 & 28.4 & 33.2 & 34.7 & 29.5 & 31.4 & 41.3 & 42.3 & 35.2 & 37.8 & 47.3 & 49.5 & 55.7 & 60.1 & \underline{61.7} & \underline{65.0} & \textbf{92.3} & \textbf{93.4} \\
UOC & 15.1 & 15.5 & 18.3 & 19.8 & 25.5 & 26.6 & 26.7 & 28.1 & 15.0 & 24.4 & 20.6 & 28.2 & 37.8 & 43.3 & 56.3 & 58.1 & \underline{61.3} & \underline{63.9} & \textbf{95.2} & \textbf{95.3} \\
XJTU & 36.7 & 36.8 & 68.5 & 74.3 & 71.3 & 72.5 & 79.8 & 80.5 & 86.6 & 88.1 & 82.1 & 85.9 & 99.1 & 99.1 & \textbf{100.0} & \textbf{100.0} & \underline{99.9} & \underline{99.9} & \textbf{100.0} & \textbf{100.0} \\
\midrule
\textbf{Average} & 33.0 & 35.0 & 45.6 & 49.6 & 47.4 & 50.5 & 51.2 & 53.2 & 53.0 & 56.3 & 50.9 & 55.8 & 64.4 & 66.1 & 72.1 & 73.3 & 75.8 & 77.6 & \textbf{92.5} & \textbf{92.9} \\
\bottomrule
\end{tabularx}
}

\caption{Complete 5-shot fault diagnosis results (F1 score and accuracy, \%). Best results are \textbf{bolded}, and second-best are \underline{underlined}.}
\label{tab:full_results_k5}
\end{table*}

\subsection{Pre-training Data Source Comparison}

\begin{table*}[t]
\centering
{\footnotesize
\setlength{\tabcolsep}{0.3mm}
\newcolumntype{Y}{>{\centering\arraybackslash}X}
\begin{tabularx}{\textwidth}{l|YY|YY|YY|YY}
\toprule
\multirow{2}{*}{\textbf{Dataset}} & \multicolumn{2}{c|}{SymTime} & \multicolumn{2}{c|}{CauKer} & \multicolumn{2}{c|}{Real Data} & \multicolumn{2}{c}{\textbf{Ours}} \\
\cmidrule(lr){2-3} \cmidrule(lr){4-5} \cmidrule(lr){6-7} \cmidrule(lr){8-9}
 & F1 & Acc & F1 & Acc & F1 & Acc & F1 & Acc \\
\midrule
Centri & 47.1$\pm$1.8 & 49.6$\pm$1.3 & 67.1$\pm$1.7 & 69.1$\pm$1.7 & 71.1$\pm$1.8 & 73.3$\pm$1.4 & 74.6$\pm$1.3 & 76.2$\pm$1.0 \\
CWRU   & 82.1$\pm$1.1 & 83.9$\pm$0.8 & 94.3$\pm$0.6 & 94.9$\pm$0.7 & 92.9$\pm$0.9 & 94.3$\pm$1.0 & 94.9$\pm$0.5 & 95.2$\pm$0.3 \\
DIRG   & 48.4$\pm$1.1 & 51.1$\pm$0.8 & 45.3$\pm$1.6 & 46.9$\pm$1.5 & 73.4$\pm$1.0 & 76.4$\pm$1.1 & 76.6$\pm$1.3 & 78.8$\pm$0.8 \\
HIT    & 71.2$\pm$1.6 & 75.1$\pm$1.3 & 68.5$\pm$1.0 & 70.3$\pm$0.9 & 88.2$\pm$1.3 & 89.8$\pm$0.9 & 89.7$\pm$1.1 & 90.3$\pm$0.8 \\
HUSTM  & 42.9$\pm$2.3 & 45.3$\pm$2.2 & 54.1$\pm$1.7 & 55.3$\pm$2.0 & 63.7$\pm$1.3 & 65.3$\pm$1.3 & 70.5$\pm$1.8 & 71.5$\pm$1.4 \\
IMS    & 84.1$\pm$1.1 & 85.9$\pm$1.1 & 72.6$\pm$0.9 & 73.9$\pm$1.2 & 88.6$\pm$1.1 & 89.9$\pm$0.8 & 91.9$\pm$0.8 & 92.4$\pm$0.6 \\
JNU    & 62.9$\pm$2.2 & 64.7$\pm$2.0 & 45.1$\pm$2.3 & 47.4$\pm$2.4 & 55.9$\pm$1.7 & 58.1$\pm$1.4 & 77.8$\pm$1.6 & 78.6$\pm$1.1 \\
NREL   & 81.6$\pm$1.1 & 82.8$\pm$0.9 & 87.7$\pm$0.6 & 88.1$\pm$0.6 & 92.1$\pm$1.1 & 93.1$\pm$1.1 & 96.5$\pm$1.1 & 96.5$\pm$0.6 \\
PHM09  & 31.8$\pm$2.7 & 32.4$\pm$2.4 & 39.3$\pm$2.7 & 39.6$\pm$2.2 & 52.5$\pm$3.6 & 53.4$\pm$2.5 & 66.8$\pm$2.4 & 67.1$\pm$2.1 \\
PU     & 56.1$\pm$1.9 & 59.2$\pm$1.8 & 54.8$\pm$1.8 & 57.9$\pm$1.9 & 56.9$\pm$2.2 & 58.1$\pm$1.9 & 64.8$\pm$1.5 & 65.8$\pm$1.1 \\
THUG   & 39.3$\pm$2.6 & 40.4$\pm$1.9 & 48.1$\pm$1.8 & 48.8$\pm$1.9 & 64.9$\pm$1.7 & 66.2$\pm$1.4 & 77.6$\pm$1.8 & 78.4$\pm$1.6 \\
UOC    & 25.9$\pm$3.0 & 31.7$\pm$2.8 & 38.5$\pm$2.5 & 40.9$\pm$3.2 & 58.9$\pm$3.1 & 61.5$\pm$2.8 & 68.6$\pm$1.6 & 70.3$\pm$1.3 \\
\midrule
\textbf{Average} & 56.1$\pm$1.9 & 58.5$\pm$1.6 & 59.6$\pm$1.6 & 61.1$\pm$1.7 & 71.6$\pm$1.7 & 73.3$\pm$1.5 & \textbf{79.2}$\pm$1.4 & \textbf{80.1}$\pm$1.1 \\
\bottomrule
\end{tabularx}
}

\caption{Few-shot performance (F1 score and accuracy, \%) under different pre-training data sources, averaged over $K \in \{1, 3, 5\}$ shots.}
\label{tab:appendix_synth_comparison}
\end{table*}

In consideration of both pre-training scale and downstream evaluation, eight datasets are designated as the \textit{Real Data} source: BJTU, HUST, KAIST, MFPT, Ottawa, SDUST, SEUST, and XJTU-SY. To mitigate data imbalance, high-volume datasets are downsampled and low-volume datasets are oversampled, maintaining a balanced relative proportion at the 2B-time-point scale. The remaining twelve datasets are used for few-shot evaluation, and Table~\ref{tab:appendix_synth_comparison} presents the results.

\subsection{Fidelity Analysis}
\begin{figure*}[t]
\centering
\includegraphics[width=\textwidth]{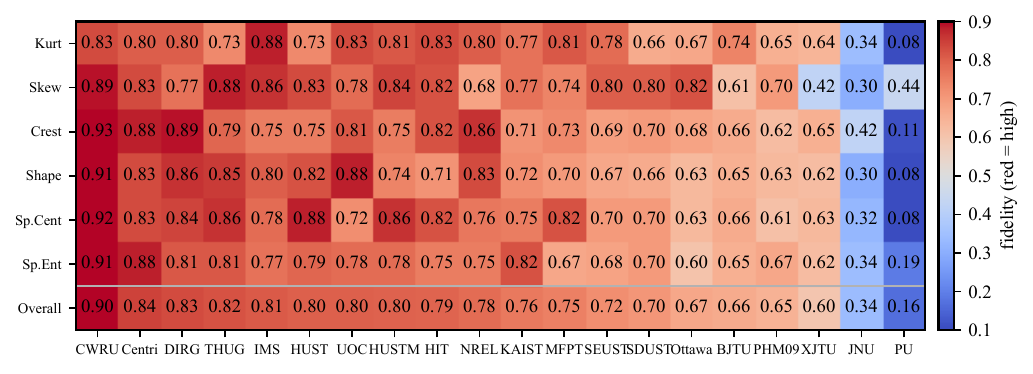}
\caption{Feature fidelity matrix with datasets sorted in descending order of overall fidelity.}
\label{fig:fidelity_matrix}
\end{figure*}

Figure~\ref{fig:fidelity_matrix} presents the fidelity scores for each of the six diagnostic features used to evaluate and compare the synthetic and real signals:
\begin{itemize}
\item \textbf{Kurtosis} quantifies the peakedness of the amplitude distribution, revealing impulsive transients induced by localized faults.
\item \textbf{Skewness} measures the asymmetry of the amplitude distribution relative to its mean.
\item \textbf{Crest factor}, defined as the ratio of the peak amplitude to the Root-Mean-Square (RMS) amplitude, evaluates the impulsiveness of the signal relative to its total energy.
\item \textbf{Shape factor}, the ratio of the RMS amplitude to the mean absolute amplitude, reflects the waveform profile relative to its average magnitude.
\item \textbf{Spectral centroid} denotes the energy-weighted mean frequency of the power spectrum, pinpointing where the spectral energy is concentrated.
\item \textbf{Spectral entropy} computes the Shannon entropy of the normalized power spectrum, evaluating the uniformity of the spectral energy distribution across frequencies.
\end{itemize}

\section{Formula--Signal Illustrations}\label{sec:appendix_formula_cards}

In this section, we present ten synthetic case examples across different fault categories and healthy states. Each case presents a generated signal excerpt paired with its corresponding physical formula and its fault characteristic frequency (if present).

\begin{figure*}[t]
\centering
\begin{minipage}{0.485\textwidth}
\begin{tcolorbox}[colback=white, colframe=black!70, colbacktitle=teal!70!black,
  coltitle=white, fonttitle=\bfseries\small, title={Outer-Race Fault},
  boxrule=0.8pt, arc=2pt, left=5pt, right=5pt, top=4pt, bottom=4pt,
  height=7.0cm, valign=top]
{\footnotesize\bfseries Signal:}\\
\includegraphics[width=0.98\linewidth]{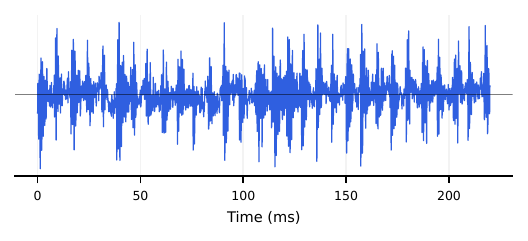}\\[1pt]
{\footnotesize\bfseries Formula:}\\
{\footnotesize
$x(t)=\sum_k A_k\,h(t-t_k)+b(t)+\eta(t)$ \quad $t_k=\frac{k}{f_\text{BPFO}}+\varepsilon_k$, \quad $A_k=A$ \quad$f_\text{BPFO}=134.2$~Hz, $f_n=2000$~Hz, $\zeta=0.065$, $f_r=51.3$~Hz, $f_s=8000$~Hz
}
\end{tcolorbox}
\end{minipage}
\hfill
\begin{minipage}{0.485\textwidth}
\begin{tcolorbox}[colback=white, colframe=black!70, colbacktitle=teal!70!black,
  coltitle=white, fonttitle=\bfseries\small, title={Inner-Race Fault},
  boxrule=0.8pt, arc=2pt, left=5pt, right=5pt, top=4pt, bottom=4pt,
  height=7.0cm, valign=top]
{\footnotesize\bfseries Signal:}\\
\includegraphics[width=0.98\linewidth]{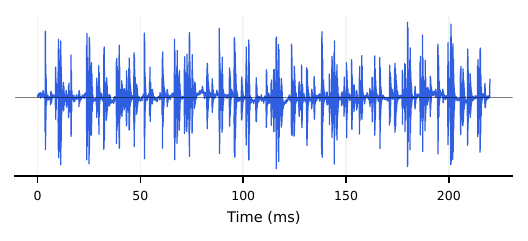}\\[1pt]
{\footnotesize\bfseries Formula:}\\
{\footnotesize
$x(t)=\sum_k A_k\,h(t-t_k)+b(t)+\eta(t)$ \quad $t_k=\frac{k}{f_\text{BPFI}}+\varepsilon_k$, \quad$A_k=A[1+\beta\cos(2\pi f_r t_k)]$ \quad$f_\text{BPFI}=820.3$~Hz, $\beta=0.74$, $f_n=10000$~Hz, $\zeta=0.042$, $f_r=141.7$~Hz, $f_s=40000$~Hz
}
\end{tcolorbox}
\end{minipage}
\end{figure*}

\begin{figure*}[t]
\centering
\begin{minipage}{0.485\textwidth}
\begin{tcolorbox}[colback=white, colframe=black!70, colbacktitle=teal!70!black,
  coltitle=white, fonttitle=\bfseries\small, title={Ball Fault},
  boxrule=0.8pt, arc=2pt, left=5pt, right=5pt, top=4pt, bottom=4pt,
  height=7.0cm, valign=top]
{\footnotesize\bfseries Signal:}\\
\includegraphics[width=0.98\linewidth]{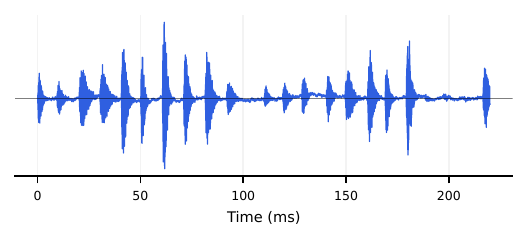}\\[1pt]
{\footnotesize\bfseries Formula:}\\
{\footnotesize
$x(t)=\sum_k A_k\,h(t-t_k)+b(t)+\eta(t)$ \quad $t_k=\frac{k}{2f_\text{BSF}}+\varepsilon_k$, \quad$A_k=A[1+\beta\cos(\pi f_r(1-\tfrac{d}{D}\cos\alpha)t_k)]$ \quad$f_\text{fault}=2f_\text{BSF}=100.5$~Hz, $\beta=0.63$, $f_n=8076$~Hz, $\zeta=0.013$, $f_r=19.1$~Hz, $f_s=25600$~Hz
}
\end{tcolorbox}
\end{minipage}
\hfill
\begin{minipage}{0.485\textwidth}
\begin{tcolorbox}[colback=white, colframe=black!70, colbacktitle=teal!70!black,
  coltitle=white, fonttitle=\bfseries\small, title={Compound Fault},
  boxrule=0.8pt, arc=2pt, left=5pt, right=5pt, top=4pt, bottom=4pt,
  height=7.0cm, valign=top]
{\footnotesize\bfseries Signal:}\\
\includegraphics[width=0.98\linewidth]{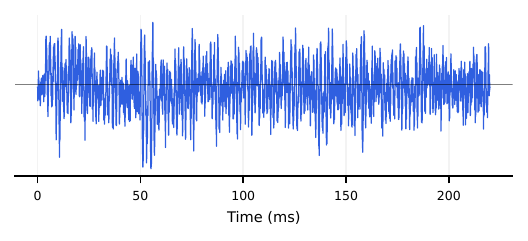}\\[1pt]
{\footnotesize\bfseries Formula:}\\
{\footnotesize
$x(t)=x_\text{outer}(t)+x_\text{inner}(t)$, each $x(t)=\sum_k A_k\,h(t-t_k)+b(t)+\eta(t)$ with $t_k=\frac{k}{f_\text{fault}}+\varepsilon_k$: outer $A_k=A$; inner $A_k=A[1+\beta\cos(2\pi f_r t_k)]$ \quad
$f_\text{BPFO}=882.0$~Hz, $f_\text{BPFI}=1342.3$~Hz, $\beta=0.76$, $f_r=185.4$~Hz, $f_s=25600$~Hz
}
\end{tcolorbox}
\end{minipage}
\end{figure*}

\begin{figure*}[t]
\centering
\begin{minipage}{0.485\textwidth}
\begin{tcolorbox}[colback=white, colframe=black!70, colbacktitle=teal!70!black,
  coltitle=white, fonttitle=\bfseries\small, title={Gear Wear},
  boxrule=0.8pt, arc=2pt, left=5pt, right=5pt, top=4pt, bottom=4pt,
  height=7.0cm, valign=top]
{\footnotesize\bfseries Signal:}\\
\includegraphics[width=0.98\linewidth]{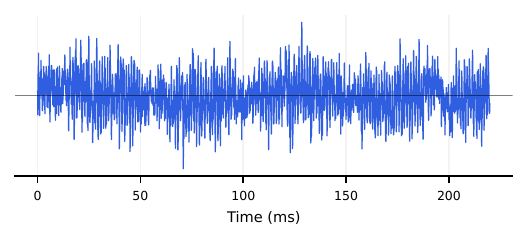}\\[1pt]
{\footnotesize\bfseries Formula:}\\
{\footnotesize
$x(t)=\sum_k A_k(t)\cos(2\pi k f_\text{GMF}t+\varphi_k(t))+p(t)+\eta(t)$ \quad$A_k(t)=1+\beta_\text{AM}\cos(2\pi f_r t)$, $\varphi_k(t)=0$, $p(t)=0$ \quad$f_\text{GMF}=772.2$~Hz, $\beta_\text{AM}=0.57$, $f_r=21.5$~Hz, $f_s=12000$~Hz
}
\end{tcolorbox}
\end{minipage}
\hfill
\begin{minipage}{0.485\textwidth}
\begin{tcolorbox}[colback=white, colframe=black!70, colbacktitle=teal!70!black,
  coltitle=white, fonttitle=\bfseries\small, title={Gear Crack},
  boxrule=0.8pt, arc=2pt, left=5pt, right=5pt, top=4pt, bottom=4pt,
  height=7.0cm, valign=top]
{\footnotesize\bfseries Signal:}\\
\includegraphics[width=0.98\linewidth]{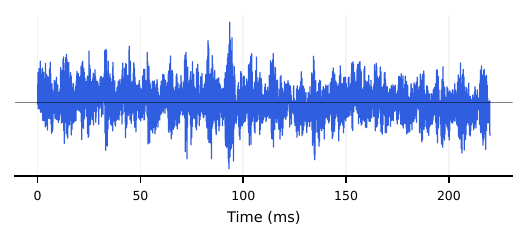}\\[1pt]
{\footnotesize\bfseries Formula:}\\
{\footnotesize
$x(t)=\sum_k A_k(t)\cos(2\pi k f_\text{GMF}t+\varphi_k(t))+p(t)+\eta(t)$ \quad$A_k(t)=1+\beta_\text{AM}\cos(2\pi f_r t)$, $\varphi_k(t)=\beta_\text{FM}\cos(2\pi f_r t)$, $p(t)=\sum_k A_p\,h_g(t-t_k)$ \quad$f_\text{GMF}=3538.5$~Hz, $\beta_\text{FM}=0.56$, $\beta_\text{AM}=0.31$, $A_p=0.68$, $f_r=98.3$~Hz, $f_s=10000$~Hz
}
\end{tcolorbox}
\end{minipage}
\end{figure*}

\begin{figure*}[t]
\centering
\begin{minipage}{0.485\textwidth}
\begin{tcolorbox}[colback=white, colframe=black!70, colbacktitle=teal!70!black,
  coltitle=white, fonttitle=\bfseries\small, title={Gear Missing Tooth},
  boxrule=0.8pt, arc=2pt, left=5pt, right=5pt, top=4pt, bottom=4pt,
  height=7.0cm, valign=top]
{\footnotesize\bfseries Signal:}\\
\includegraphics[width=0.98\linewidth]{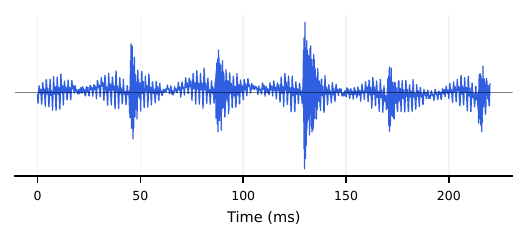}\\[1pt]
{\footnotesize\bfseries Formula:}\\
{\footnotesize
$x(t)=\sum_k A_k(t)\cos(2\pi k f_\text{GMF}t+\varphi_k(t))+p(t)+\eta(t)$ \quad$A_k(t)=1+\beta_\text{AM}\cos(2\pi f_r t)$, $\varphi_k(t)=\beta_\text{FM}\cos(2\pi f_r t)$, $p(t)=\sum_k A_p\,h_g(t-t_k)$ \quad$f_\text{GMF}=560.4$~Hz, $\beta_\text{AM}=0.62$, $\beta_\text{FM}=0.25$, $A_p=0.71$, $f_r=23.3$~Hz, $f_s=16000$~Hz
}
\end{tcolorbox}
\end{minipage}
\hfill
\begin{minipage}{0.485\textwidth}
\begin{tcolorbox}[colback=white, colframe=black!70, colbacktitle=teal!70!black,
  coltitle=white, fonttitle=\bfseries\small, title={Gear Broken Tooth},
  boxrule=0.8pt, arc=2pt, left=5pt, right=5pt, top=4pt, bottom=4pt,
  height=7.0cm, valign=top]
{\footnotesize\bfseries Signal:}\\
\includegraphics[width=0.98\linewidth]{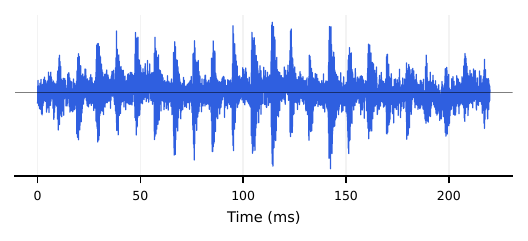}\\[1pt]
{\footnotesize\bfseries Formula:}\\
{\footnotesize
$x(t)=\sum_k A_k(t)\cos(2\pi k f_\text{GMF}t+\varphi_k(t))+p(t)+\eta(t)$ \quad$A_k(t)=1+\beta_\text{AM}\cos(2\pi f_r t)$, $\varphi_k(t)=\beta_\text{FM}\cos(2\pi f_r t)$, $p(t)=\sum_k A_p\,h_g(t-t_k)$ \quad$f_\text{GMF}=5098.5$~Hz, $\beta_\text{AM}=0.91$, $\beta_\text{FM}=0.41$, $A_p=2.21$, $f_r=106.2$~Hz, $f_s=64000$~Hz
}
\end{tcolorbox}
\end{minipage}
\end{figure*}

\begin{figure*}[t]
\centering
\begin{minipage}{0.485\textwidth}
\begin{tcolorbox}[colback=white, colframe=black!70, colbacktitle=teal!70!black,
  coltitle=white, fonttitle=\bfseries\small, title={Healthy Gear},
  boxrule=0.8pt, arc=2pt, left=5pt, right=5pt, top=4pt, bottom=4pt,
  height=7.0cm, valign=top]
{\footnotesize\bfseries Signal:}\\
\includegraphics[width=0.98\linewidth]{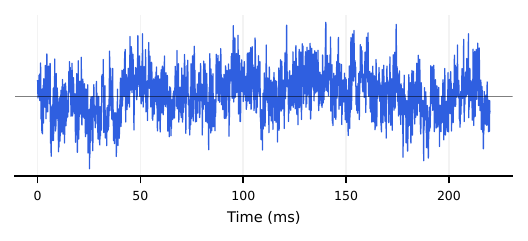}\\[1pt]
{\footnotesize\bfseries Formula:}\\
{\footnotesize
$x(t)=\sum_k \cos(2\pi k f_\text{GMF}t)+\eta(t)$ ($A_k{=}1,\varphi_k{=}0,p{=}0$) \quad$f_\text{GMF}=1312.4$~Hz, $f_r=54.7$~Hz, $f_s=12000$~Hz
}
\end{tcolorbox}
\end{minipage}
\hfill
\begin{minipage}{0.485\textwidth}
\begin{tcolorbox}[colback=white, colframe=black!70, colbacktitle=teal!70!black,
  coltitle=white, fonttitle=\bfseries\small, title={Healthy Bearing},
  boxrule=0.8pt, arc=2pt, left=5pt, right=5pt, top=4pt, bottom=4pt,
  height=7.0cm, valign=top]
{\footnotesize\bfseries Signal:}\\
\includegraphics[width=0.98\linewidth]{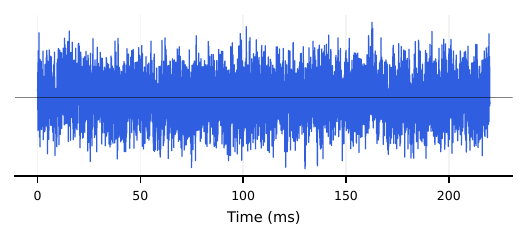}\\[1pt]
{\footnotesize\bfseries Formula:}\\
{\footnotesize
$x(t)=b(t)+\eta(t)$ \quad$f_n=7000$~Hz, $\zeta=0.05$, $f_r=178.6$~Hz, $f_s=64000$~Hz
}
\end{tcolorbox}
\end{minipage}
\end{figure*}

\end{document}